\documentclass[11pt]{article}

\usepackage[a4paper,margin=1in]{geometry}
\usepackage[T1]{fontenc}
\usepackage{lmodern}
\usepackage{microtype}
\usepackage{amsmath,amssymb,amsthm,mathtools}
\usepackage{graphicx}
\usepackage{booktabs}
\usepackage{array}
\usepackage{enumitem}
\usepackage{xcolor}
\usepackage{algorithm}
\usepackage{adjustbox}
\usepackage{comment}
\usepackage[numbers]{natbib}
\usepackage[colorlinks=true,linkcolor=blue!60!black,citecolor=blue!60!black,urlcolor=blue!60!black]{hyperref}

\theoremstyle{plain}

\newtheorem{proposition}{Proposition}
\newtheorem{lemma}{Lemma}

\theoremstyle{definition}

\newtheorem{example}{Example}
\theoremstyle{remark}
\newtheorem{remark}{Remark}

\newenvironment{keywords}{\par\medskip\noindent\textbf{Keywords:}\ }{\par}

\newcommand{\Rbb}{\mathbb{R}}
\newcommand{\Pbb}{\mathbb{P}}
\newcommand{\cH}{\mathcal{H}}
\newcommand{\cP}{\mathcal{P}}
\newcommand{\cN}{\mathcal{N}}
\newcommand{\cM}{\mathcal{M}}
\newcommand{\tr}{\operatorname{tr}}
\newcommand{\id}{\mathrm{id}}
\newcommand{\HS}{\mathrm{HS}}

\newif\ifdraft\draftfalse %

\allowdisplaybreaks
\title{Generative Flows via Lifted Gaussian Transport}

\author{%
\begin{tabular}{@{}c@{\hspace{1.5em}}c@{\hspace{1.5em}}c@{}}
Luca Raffo & Leonardo V.\ Santoro & Victor M.\ Panaretos \\
{\small\texttt{{luca.raffo@epfl.ch}}} & {\small\texttt{{leonardo.santoro@epfl.ch}}} & {\small\texttt{{victor.panaretos@epfl.ch}}} \\[1.5ex]
\multicolumn{3}{c}{EPFL, Lausanne, Switzerland}
\end{tabular}}

\date{}

\begin{document}

\maketitle

\begin{abstract}
We propose Lifted Gaussian Transport (LGT), a flow-based generative model whose velocity field is available in closed form and requires only kernel evaluations and linear algebra. Given samples from a target distribution on $\mathbb R^d$, we lift both the target and a reference noise distribution to Gaussian measures on a reproducing kernel Hilbert space (RKHS), through their kernel mean and covariance embeddings. The closed-form Bures--Wasserstein geodesic between these measures induces an affine velocity field on the RKHS, which we bring back to $\mathbb R^d$ by forward matching, moving each particle in the direction whose feature-map image best approximates the prescribed feature displacement.
We characterise the resulting projection error through a Riemannian analysis and introduce the lifting ratio, which quantifies the fraction of the prescribed displacement captured by the projection. By recomputing the lift after each step, our method induces a gradient flow of the squared Wasserstein distance between the lifted measures, with instantaneous decay rate is determined exactly by the average lifting ratio.
The method requires no neural network training and admits an efficient, parallelised implementation on GPUs. Experiments on handwritten digits show that, through explicit regularisation, it achieves sample quality and diversity competitive with the neural baselines considered, at a fraction of their computational cost. More broadly, this approach opens a path towards a more tractable understanding of how regularisation governs generalisation in flow-based generative models.
\end{abstract}


\section{Introduction}\label{sec:intro}

Generative modelling, the task of producing samples from an unknown target distribution $\Pbb_1$ given a finite collection of samples drawn from it, has received considerable attention in statistics and machine learning. It underlies many recent advances in artificial intelligence, including transformer-based large language models \cite{vaswani2017attention,brown2020language} and image generation \cite{ho2020denoising}.

A widely used framework for generative modelling is to transport samples from a reference distribution to the target. This includes denoising diffusion probabilistic models \citep{ho2020denoising,song2021score} and related approaches such as flow matching \citep{lipman2023flow} and stochastic interpolants \citep{albergo2023building,albergoboffivandeneijnden2023}. These methods evolve a simple initial distribution $\Pbb_0$, typically a standard Gaussian, towards the target $\Pbb_1$ through deterministic or stochastic dynamics. In the deterministic formulation, the evolution follows an ordinary differential equation (ODE) $\dot X_t = v_t(X_t)$ with a time-dependent velocity field $v_t$. Its solution induces a family of distributions $\{\Pbb_t\}_{t\in[0,1]}$ interpolating between $\Pbb_0$ and $\Pbb_1$: integrating the ODE from a sample $X\sim \Pbb_0$ yields a point distributed according to the target, $X_1\sim\Pbb_1$.
In practice, the velocity field is parametrised by a neural network and estimated by minimising a regression objective constructed from a finite sample from $\Pbb_1$.

Flow-based approaches have produced strong empirical results, but they typically come with two costs: (1) a commitment to a parametric neural architecture, which must be trained at substantial computational expense, and (2) a reliance on implicit regularisation, arising from the architecture and the optimisation procedure, to generalise beyond the training sample \cite{kadkhodaie2024generalization,kamb2025analytic,bonnaire2025why}. This regularisation is difficult to characterise theoretically and offers limited control over the properties of the learned generative model.

\medskip

We propose an alternative framework for generative sampling, based on Gaussian embeddings of distributions in a reproducing kernel Hilbert space (RKHS). These embeddings give a rich representation of distributions, with an analytically tractable transport structure through Bures-Wasserstein optimal transport. We keep the velocity-field formulation and \emph{fit} a time-dependent vector field $\tilde b_t:\mathbb R^d\to\mathbb R^d$ whose ODE flow transports the initial noise $\mathbb P_0$ towards the target $\mathbb P_1$. However, we do not learn this field by optimising a neural network, but rather construct it nonparametrically, by pulling back a closed-form velocity field from the embedding space, where the transport geometry is explicit. The result is a generative model whose construction is analytic and whose regularisation can be characterised directly. In our experiments, it produces samples of quality and diversity competitive with that of the neural baselines tested, at a fraction of the fitting cost.

\paragraph{Generative Flows via Kernel Embeddings.}

Let $P$ be a probability law on $\mathbb R^d$, and let $k$ be a kernel on $\mathbb R^d\times\mathbb R^d$, with reproducing kernel Hilbert space (RKHS) $\mathcal H$ and feature map $\varphi(x)=k(x,\cdot)$.
The kernel mean embedding $m_P$ of $P$ \citep{smola2007hilbert,sriperumbudur2010hilbert,gretton2012kernel} and its covariance operator $\Sigma_P$ \citep{fukumizu2004dimensionality,muandet2017kernel} are respectively the mean and covariance of the feature map $\varphi(X)$, for $X\sim P$. More precisely, for every $f,g\in\mathcal H$,
\[
\langle f,m_P\rangle_{\mathcal H}=\mathbb E[f(X)],
\qquad
\langle f,\Sigma_P g\rangle_{\mathcal H}
=\operatorname{Cov}(f(X),g(X)).
\]

Jointly, they represent $P$ through a vector and an operator on $\mathcal H$, and define a Gaussian measure
\[
\mathcal N_P=\mathcal N(m_P,\Sigma_P)
\]
on $\mathcal H$, which we call the \emph{Gaussian lift} (or \emph{embedding}) of $P$.
For a suitable universal kernel, the Gaussian measures built from the mean embedding and the uncentred second-moment operator of two distinct nonatomic laws are mutually singular \citep{santoro2026separation}, and any pair of such embeddings retains the corresponding \emph{likelihood ratio} \cite{santoro2025likelihood}.
Despite the mutual singularity, the optimal transport map between two such Gaussian embeddings typically exists, and admits a simple and well-known explicit formula \citep{gelbrich1990formula,cuesta1996lower,masarotto2019procrustes,santoro2025large,yun2025gaussian}. By lifting probability laws to the RKHS, we can therefore use Gaussian optimal transport to construct an explicit displacement between them.

Lifted Gaussian Transport (LGT) uses this displacement to fit a velocity field in $\mathbb R^d$ that transports samples to the target distribution, by seeking a velocity field in $\mathbb R^d$ whose action through the feature map reproduces the motion in $\mathcal H$ prescribed by the explicit Gaussian transport map. This cannot generally be achieved exactly, as the features of points in $\mathbb R^d$ form a $d$-dimensional manifold $\varphi(\mathbb R^d)$ in $\mathcal H$, and a displacement in $\mathcal H$ need not be tangent to this manifold.
Instead, we choose the velocity in $\mathbb R^d$ whose image under the differential of $\varphi$ best approximates the prescribed displacement. We call this procedure \emph{forward matching}. Geometrically, it amounts to projecting the displacement onto the tangent space of $\varphi(\mathbb R^d)$, retaining its tangential component and discarding its normal component. We call the fraction of the displacement retained the \emph{lifting ratio}, which is determined by the angle between the displacement and the tangent space.

\begin{figure}[t]
\centering
\includegraphics[width=\textwidth]{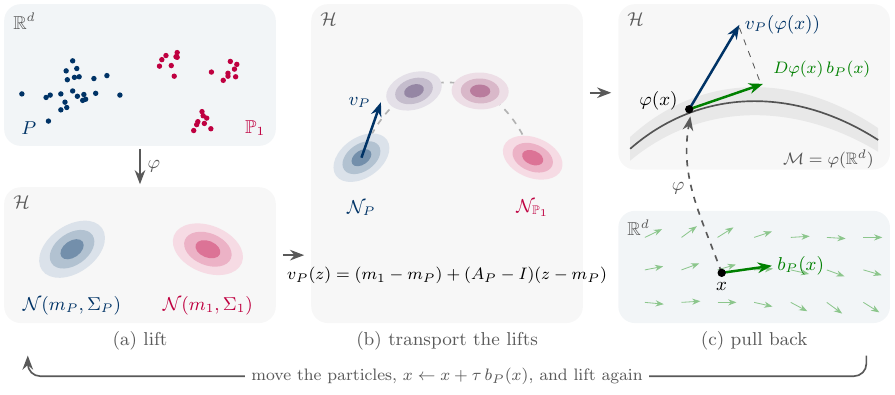}
\caption{Lifted Gaussian Transport. (a) The current law $P$ of the particles, initially the source $\Pbb_0$, and the target $\Pbb_1$ are lifted to Gaussian measures on the RKHS $\cH$ through their kernel mean and covariance embeddings. (b) The optimal transport between the two lifts is explicit: the geodesic between them (dashed) starts with the affine feature velocity $v_P$ of~\eqref{eq:feature-velocity}, which assigns a displacement to every point of $\cH$. (c) The feature velocity at $\varphi(x)$ is pulled back to $\Rbb^d$ by projecting it on the tangent space of the embedded data manifold $\cM=\varphi(\Rbb^d)$; this gives the velocity $b_P(x)$ of the particle. The particles take a step along $b_P$ and the lift is recomputed.}
\label{fig:schematic}
\end{figure}

Given that part of the prescribed displacement is discarded in the projection, a single step of this kind does not reach the target. LGT therefore proceeds by iteratively re-lifting and transporting.
This iterative procedure has a clean variational interpretation: in the limit of infinitesimal steps, it corresponds to the Wasserstein gradient flow of
\[
F(P)=\frac12 W_2^2(\mathcal N_P,\mathcal N_{\Pbb_1}),
\]
half the squared Wasserstein distance between the Gaussian lifts of \(P\) and the target. Along this flow, the functional decays at an instantaneous rate given by the average lifting ratio of the particles. This holds formally for the exact flow, and rigorously for the ridge-regularised flow (up to an explicit correction factor). In other words, the lifting ratio both measures how well the embedding geometry accommodates the prescribed transport, and also determines the rate at which the method converges.

As in neural generative methods such as flow matching and DDPMs, a naive implementation of LGT yields a flow that collapses onto the empirical distribution $\hat{\mathbb P}_1$ of the training sample (i.e. \emph{memorises} it). This is to be expected: for a characteristic kernel, the objective decreased by the flow vanishes only when the lifted distribution matches that of the training sample.
Yet neural generative methods, when properly trained, are observed to generalise beyond their training data. This is commonly attributed to the \emph{implicit} regularisation induced by the network architecture and training procedure: the inductive biases of the parametrisation \citep{kadkhodaie2024generalization,kamb2025analytic}, its finite capacity \citep{yoon2023diffusion,gu2025memorization}, and early stopping of the optimiser \citep{bonnaire2025why}.
Instead, LGT relies on \emph{explicit} regularisation through a small number of interpretable and independently controllable choices that control the representation and resolution at which the target distribution is captured, and hence the extent to which the flow fits the empirical distribution.

\paragraph{Contributions.} The paper makes the following contributions.
 \begin{itemize}
    \item We introduce Lifted Gaussian Transport (LGT), a generative flow built from the explicit optimal transport between Gaussian lifts of probability distributions into an RKHS, pulled back to the data space by forward matching (Section~\ref{sec:method}). We show that forward matching amounts to an orthogonal projection onto the tangent space of the embedded data manifold, and introduce the lifting ratio to quantify the fraction of the prescribed displacement retained by this projection.

    \item We establish a variational interpretation of the iterative LGT procedure: by recomputing the Gaussian lifts after every transport step, the resulting evolution follows the Wasserstein gradient flow of half the squared Wasserstein distance between the lifts, with an instantaneous decay rate given exactly by the average lifting ratio. We derive this identity formally for the exact dynamics and establish a rigorous result for a ridge-regularised version, whose decay rate includes an explicit correction factor (Section~\ref{sec:gradflow}).

    \item We develop an algorithm with explicit regularisation strategy based on early stopping, Nystr\"om features, and ridge or entropic penalties. A key feature of LGT is the separation between data representation, determined by the kernel and the coordinates on which it acts, and generative transport. This allows the representation to be designed or learned independently, while retaining the same closed-form transport construction (Section~\ref{sec:outline}).

       \item We evaluate LGT on handwritten digits against flow matching and diffusion models, as well as latent-space models. Using an evaluation protocol that excludes copies of training samples, we find that LGT achieves sample quality and generalisation competitive with the neural baselines considered, at a fraction of their fitting and tuning cost (Section~\ref{sec:experiments}).

\end{itemize}

The theoretical analysis of the flow, namely its well-posedness in the infinite-sample limit, its convergence and its generalisation, are the subject of a companion paper \citep{santoro2026explicit}.

\paragraph{Outline.} Section~\ref{sec:background} recalls kernel embeddings, optimal transport between Gaussian measures and Wasserstein gradient flows. Section~\ref{sec:method} introduces LGT and its forward-matching construction. Section~\ref{sec:outline} discusses regularisation and presents the practical algorithm. Section~\ref{sec:experiments} evaluates LGT on handwritten digits, and Section~\ref{sec:discussion} gives some concluding remarks. Proofs and experimental details are collected in Appendices~\ref{app:proofs} and~\ref{app:impl}, respectively.

\subsection{Related work}\label{sec:related}

\paragraph{Generative modelling.} Learning to sample from a distribution known only through examples has been approached with adversarial networks \citep{goodfellow2014generative}, variational autoencoders \citep{kingma2014auto} and normalising flows \citep{papamakarios2021normalizing}, and is now led by diffusion models \citep{sohl2015deep,ho2020denoising,song2021score} and their deterministic counterparts, flow matching, rectified flows and stochastic interpolants \citep{lipman2023flow,liu2023flow,albergo2023building}. Careful design of noise schedules, networks and samplers has been key to the state of the art in image generation \citep{karras2022elucidating}, and latent models reduce its cost \citep{rombach2022high}. The main challenges are the cost of training; the number of network evaluations needed for sampling, which distillation and consistency models reduce \citep{song2023consistency}; the reliance of evaluation on feature-based scores \citep{heusel2017gans,kynkaanniemi2019improved} that do not always agree with human judgement \citep{stein2023exposing}; and understanding why trained models generalise.
Indeed, with an empirical target, the exact minimisers of the objectives of diffusion models and flow matching reproduce the training set \citep{scarvelis2025closed,bertrand2025closed,gu2025memorization}, and trained models do copy training images in some regimes \citep{carlini2023extracting,somepalli2023diffusion,yoon2023diffusion}. Within restricted network classes, diffusion models attain nearly minimax rates of density estimation \citep{oko2023diffusion}, but the generalisation of trained networks has been traced to the inductive biases of the architecture, such as locality and equivariance \citep{kadkhodaie2024generalization,kamb2025analytic}, to the dynamics of training \citep{bonnaire2025why}, and to a reliance on the mean and covariance of the data over much of the generation \citep{wang2024unreasonable,li2024understanding}.

\paragraph{Kernel methods.} Kernel embeddings provide a way to represent and compare distributions through the moments of their feature representation in an RKHS, with applications ranging from two-sample testing and conditional independence to kernel divergences \citep{gretton2012kernel,muandet2017kernel,fukumizu2004dimensionality,bach2022information}. Together, the first and second-moment embeddings define a Gaussian lift, whose transport distances compare distributions \citep{zhang2020optimal}; remarkably, the corresponding Gaussian measures are mutually singular for distinct nonatomic distributions under characteristic kernels \citep{santoro2026separation}, a property that also yields likelihood-ratio tests \citep{santoro2025likelihood}. Kernel methods have also been used for sample generation, through kernel herding \citep{chen2010super}, MMD-trained generators \citep{li2015generative,dziugaite2015training} and MMD gradient flows \citep{arbel2019maximum}, with extensions based on regularisation, slicing and learned kernels \citep{glaser2021kale,hertrich2024generative,galashov2025deep}. Nystr\"om approximations and random features enable computation at scale \citep{williams2001using,rahimi2007random} with added  beneficial regularising effects \citep{rudi2015less}.

\paragraph{Gaussian optimal transport.} Optimal transport (OT) provides a framework for comparing probability distributions through the cost of moving mass between them. Its associated metric is known as Wasserstein distance. In the case of Gaussian measures, such distance admits an explicit expression in terms of their means and covariance operators, as does the optimal transport map between them \citep{dowson1982frechet,gelbrich1990formula}. In particular, the distance decomposes into a Euclidean contribution from the means and the Bures--Wasserstein distance between the covariance operators \citep{bhatia2019bures}. These results extend to Gaussian measures on separable Hilbert spaces \citep{cuesta1996lower,masarotto2019procrustes} including results on large sample theory \cite{santoro2025large, jaffe2026large}, existence of transport maps \citep{santoro2026statistical, yun2025gaussian} and entropic regularisation \citep{janati2020entropic,mallasto2022entropy,minh2023entropic}. Gradient flows over Gaussian measures also underpin Gaussian variational inference \citep{lambert2022variational} and barycentres \citep{chewi2020gradient, altschuler2021averaging}.

\section{Background}\label{sec:background}

We briefly review the three ingredients underlying our method: kernel embeddings of probability distributions, optimal transport between Gaussian measures, and Wasserstein gradient flows.

\subsection{Kernel embeddings and Gaussian lifts}\label{sec:bg-kernels}

Let $k$ be a bounded positive definite kernel on $\mathbb R^d$. Kernel methods represent points in the data space (typically $\mathbb{R}^d$) through features in a (possibly infinite-dimensional) Hilbert space, where nonlinear relationships can be studied using linear operations. The kernel $k$ defines such a space, its reproducing kernel Hilbert space (RKHS) $\mathcal H$ together with a canonical feature map $\varphi(x)=k(x,\cdot)\in\mathcal H$, satisfying $k(x,y)=\langle\varphi(x),\varphi(y)\rangle_{\mathcal H}$ \citep{berlinet2004reproducing}. The kernel mean embedding of a distribution $P$ on $\mathbb R^d$ is the mean of its features, $m_P=\int\varphi\,dP\in\mathcal H$. The kernel is called \emph{characteristic} if the map $P\mapsto m_P$ is injective, in which case the embedding loses no information about the distribution \citep{sriperumbudur2010hilbert,sriperumbudur2011universality}. A standard example is the Gaussian kernel $k_\sigma(x,y)=e^{-|x-y|^2/(2\sigma^2)}$, where $|\cdot|$ denotes the Euclidean norm. The distance $\|m_P-m_{P'}\|_{\mathcal H}$ between two mean embeddings is known as Maximum Mean Discrepancy (MMD) \citep{gretton2012kernel}, on which much of the success of kernel methods for comparing distributions rests \citep{muandet2017kernel}.

Beyond their mean, the features of a random point $X\sim P$ also have a covariance, namely the operator
\[\Sigma_P=\int\big(\varphi(x)-m_P\big)\otimes\big(\varphi(x)-m_P\big)\,dP(x)\]
on $\cH$, where $(a\otimes b)c=\langle b,c\rangle a$. Since the kernel is bounded, $\Sigma_P$ is positive and of finite trace, and it is therefore the covariance operator of a Gaussian measure on $\cH$. We call
\begin{equation}\label{eq:GaussianLift}
       \cN_P:=\cN(m_P,\Sigma_P)
\end{equation}
the \emph{Gaussian lift} of $P$: the Gaussian measure on the feature space that shares the mean and covariance of the features of $P$. The lift is a parametric object, determined by two moments, but it represents a nonparametric one. In particular,  when the kernel is characteristic, two distributions with the same lift coincide. Furthermore, for a bounded $C_0$-universal kernel, the Gaussian measures $\cN(m_P,S_P)$ and $\cN(m_{P'},S_{P'})$, built from the mean and the uncentred second-moment operator $S_P=\int\varphi\otimes\varphi\,dP$, are mutually singular whenever the distributions $P\ne P'$ are distinct and nonatomic \cite{santoro2026separation}.

In computations, the feature map $\varphi$ is replaced by a finite-dimensional one, $\varphi_L:\Rbb^d\to\Rbb^m$, with $\langle\varphi_L(x),\varphi_L(y)\rangle\approx k(x,y)$; random Fourier features \citep{rahimi2007random} and Nystr\"om features \citep{williams2001using} are the two standard choices.
We formulate our construction for a general feature map $\varphi:\Rbb^d\to\cH$ into a real separable Hilbert space $\cH$, which covers also the finite-dimensional cases.

\subsection{Optimal transport between Gaussian measures}\label{sec:bg-ot}

Given two probability measures $\mu,\nu$ with finite second moments on a Hilbert space, their quadratic Wasserstein distance is
\[
W_2^2(\mu,\nu)=\inf_{(U,V)}\mathbb E\|U-V\|^2,
\]
where the infimum is over all pairs of random elements with marginal distributions $\mu$ and $\nu$. When the infimum is attained by a pair of the form $V=T(U)$, the map $T$ is called an \emph{optimal transport map}: it pushes $\mu$ onto $\nu$ while minimising the expected squared displacement.

For Gaussian measures, both the distance and the optimal map admit explicit expressions. Consider two Gaussian measures $\cN(m_0,\Sigma_0)$ and $\cN(m_1,\Sigma_1)$ on $\Rbb^r$, with $\Sigma_0$ positive definite. The optimal map is affine,
\begin{equation}\label{eq:bures-map}
T(z)=m_1+A(z-m_0),\qquad
A=\Sigma_0^{-1/2}\big(\Sigma_0^{1/2}\Sigma_1\Sigma_0^{1/2}\big)^{1/2}\Sigma_0^{-1/2},
\end{equation}
where $A$ is the unique positive semidefinite solution of $A\Sigma_0 A=\Sigma_1$, and the distance is \citep{gelbrich1990formula}:
\begin{equation}\label{eq:gelbrich}
W_2^2\big(\cN(m_0,\Sigma_0),\cN(m_1,\Sigma_1)\big)
=\|m_0-m_1\|^2+\tr\Sigma_0+\tr\Sigma_1
-2\tr\big(\Sigma_0^{1/2}\Sigma_1\Sigma_0^{1/2}\big)^{1/2}.
\end{equation}
The covariance contribution in~\eqref{eq:gelbrich}, which we denote by $d_0(\Sigma_0,\Sigma_1)^2$, is the squared Bures--Wasserstein distance, and $A$ is often called the \emph{Bures map}.

Both formulas extend to Gaussian measures on a separable Hilbert space \citep{gelbrich1990formula,cuesta1996lower}. The distance is still given by~\eqref{eq:gelbrich}, while the map~\eqref{eq:bures-map} is optimal whenever $A$ exists as a bounded operator, for instance when the Cameron--Martin space of the second measure is contained in that of the first (Lemma~\ref{lem:douglas}); see also \cite{masarotto2019procrustes}, and the recent characterisation  in \cite{yun2025gaussian}.

Along the optimal map, mass moves along straight lines: the measures
\[
\big((1-t)\id+tT\big)_\#\cN(m_0,\Sigma_0),\qquad t\in[0,1],
\]
form a constant-speed Wasserstein geodesic between the two Gaussian measures, and are themselves Gaussian. The geodesic is generated by an affine velocity field, whose initial value is the displacement
\[
T(z)-z=(m_1-m_0)+(A-I)(z-m_0).
\]

\subsection{Wasserstein gradient flows}\label{sec:bg-wgf}

Let $F$ be a functional on $\mathcal P_2(\Rbb^d)$, the space of probability distributions with finite second moments. Consider particles evolving according to $\dot X_\tau=b_\tau(X_\tau)$, and let $P_\tau$ denote the distribution of $X_\tau$. The resulting family satisfies the continuity equation
\[
\partial_\tau P_\tau+\nabla\cdot(P_\tau b_\tau)=0.
\]
Suppose $F$ admits a first variation $\frac{\delta F}{\delta P}$, in the sense that
\[
\left.\frac{d}{d\epsilon}F\big((\id+\epsilon u)_\#P\big)\right|_{\epsilon=0}
=\int\left\langle\nabla\frac{\delta F}{\delta P},u\right\rangle\,dP
\]
for suitable displacement fields $u$. The vector field $\nabla\frac{\delta F}{\delta P}$ is then the \emph{Wasserstein gradient} of $F$ at $P$. Choosing
\[
b_\tau=-\nabla\frac{\delta F}{\delta P_\tau}
\]
gives the steepest descent of $F$ in the quadratic Wasserstein geometry, with energy dissipation
\[
\frac{d}{d\tau}F(P_\tau)
=-\int\left|\nabla\frac{\delta F}{\delta P_\tau}\right|^2\,dP_\tau.
\]
The resulting evolution is the \emph{Wasserstein gradient flow} of $F$ \citep{ambrosio2008gradient}. More generally, measuring particle displacements with a position-dependent Riemannian metric $G(x)$ replaces the velocity by $-G(x)^{-1}\nabla\frac{\delta F}{\delta P}$.

A familiar example is the gradient flow of half the squared MMD to a target distribution $\Pbb_1$, for which $ F(P)=\frac12\|m_P-m_{\Pbb_1}\|_{\cH}^2.$
For a differentiable kernel, its velocity is the gradient of the witness function $
x\longmapsto\langle m_{\Pbb_1}-m_P,\varphi(x)\rangle_{\cH}$,
which drives particles towards regions where the target has greater kernel mean embedding \citep{arbel2019maximum}.

\section{Lifted Gaussian Transport}\label{sec:method}
Our goal is to construct a velocity field on $\Rbb^d$ whose flow transports a source distribution $\Pbb_0$ towards a target distribution $\Pbb_1$, thereby providing a mechanism for generative sampling. The source is chosen to be easy to sample from, whereas the target is unknown and accessible only through a finite training sample $y_1,\dots,y_n$. We therefore use its empirical distribution $\hat\Pbb_1=\frac1n\sum_{i=1}^n\delta_{y_i}$ as a proxy for $\Pbb_1$. The central challenge is to construct a velocity field from these samples that captures the displacement towards the target and can be evaluated at arbitrary points, without merely transporting to the training observations.

To this end, we represent distributions through the mean and covariance of their features in an RKHS, which together define their Gaussian lifts \eqref{eq:GaussianLift}. We draw an initial cloud $x_1,\dots,x_N$ from $\Pbb_0$ and consider its evolving distribution $P$. The Gaussian lift of the target remains fixed, while the lift of $P$ changes as the particles move. We first use the Wasserstein geometry of these Gaussian lifts to identify a displacement in the feature space, and then construct a velocity field on $\Rbb^d$ that approximates this displacement.

\medskip

More precisely, we proceed in three stages (see Figure~\ref{fig:schematic}).
\begin{enumerate}
       \item We \emph{lift} the two distributions to Gaussian measures on the feature space, where the Bures--Wasserstein theory of Section~\ref{sec:bg-ot} gives an explicit affine velocity field (Section~\ref{sec:transport}).

       \item We \emph{pull back} this velocity field to $\Rbb^d$, by choosing for each particle the velocity whose image under the differential of the feature map best approximates it. The information lost in this step is described geometrically by the \emph{lifting ratio} (Section~\ref{sec:pullback}).

       \item Since this loss prevents a single step from reaching the target, we \emph{iterate}, lifting the particles again after every step. We show that the resulting procedure is a Wasserstein gradient flow whose rate is given by the lifting ratio (Section~\ref{sec:gradflow}).

\end{enumerate}
In practice, the whole construction reduces to linear algebra on kernel matrices (Section~\ref{sec:outline}).

\medskip

Throughout, the feature map is assumed to satisfy the following conditions:
\begin{description}[leftmargin=0pt, labelindent=0pt, labelwidth=0pt, labelsep=0pt]
    \item[\textbf{Assumption $(\Phi)$}. ]
    The feature map $\varphi:\Rbb^d\to\cH$, with values in a separable
    Hilbert space and kernel $k(x,y)=\langle\varphi(x),\varphi(y)\rangle$,
    is twice Fréchet differentiable, and it is bounded with bounded
    derivatives $\kappa_j:=\sup_x\|D^j\varphi(x)\|$, $j=0,1,2$,
    which are finite.

    \item[\textbf{Assumption $(G)$}. ]
    The matrix
    \[
        G_{ij}(x)
        = \langle \partial_{x_i} k(x,\cdot),
                    \partial_{x_j} k(x,\cdot) \rangle_{\cH}
        = \partial_{x_i}\partial_{y_j} k(x,y)\big|_{y=x},
        \qquad i,j=1,\dots,d,
    \]
    is invertible for every $x$.
\end{description}

We write $G(x):=D\varphi(x)^*D\varphi(x)$ for the matrix in (G).
Both assumptions hold, for instance, for the Gaussian kernel with its canonical feature map, for which $G=\sigma^{-2}I$ (Lemma~\ref{lem:deriv-reproducing}).

\subsection{Lift: Gaussian optimal transport in feature space}\label{sec:transport}

Given the two clouds of particles in $\Rbb^d$, one of noise and one of data,
 we want to evolve noise samples, including new ones, so that they end up distributed like the data. To do so, we work with the lifts of the two clouds, which are Gaussian measures on $\cH$ between which optimal transport is explicit.

Write $\cN_{\Pbb_1}=\cN(m_1,\Sigma_1)$ for the lift of the target $\Pbb_1$ (in practice $\hat\Pbb_1$), and $\cN_P=\cN(m_P,\Sigma_P)$ for the lift of the current particles, which are initially the noise draws. By Section~\ref{sec:bg-ot}, the optimal map from $\cN_P$ to $\cN_{\Pbb_1}$ is the affine map $T_P(\phi)=m_1+A_P(\phi-m_P)$, where the Bures map $A_P$ solves $A\Sigma_PA=\Sigma_1$.
Interpolating along this map gives the Wasserstein geodesic between the two lifts. The velocity field at the start of the geodesic is given by
\begin{equation}\label{eq:feature-velocity}
v_P(\phi):= (m_1-m_P)+(A_P-I)(\phi-m_P),
\end{equation}
which we call the \emph{feature velocity}, and is well defined and linear on $\cH$.
We remark that the {well-posedness}, existence and boundedness of the optimal map is not trivial, given the infinite dimensional setting. The next proposition gives sufficient conditions to that effect, for suitably near Gaussian lifts.

\begin{proposition}
       \label{prop:lift}
Assume $(\Phi)$. Let $\Pbb_1$ be the empirical distribution and $P$ a law on $\Rbb^d$.
\begin{enumerate}
\item[(i)] The lift $\cN_P=\cN(m_P,\Sigma_P)$ is a well defined Gaussian measure on $\cH$.
\item[(ii)] If $k$ is characteristic, $W_2^2(\cN_P,\cN_{\Pbb_1}) = 0$ if and only if $P=\Pbb_1$.
\item[(iii)] If $W_2(\cN_P,\cN_{\Pbb_1})<\lambda_{\min}^+(\Sigma_1)^{1/2}$, where $\lambda_{\min}^+(\Sigma_1)$ is the smallest positive eigenvalue of the finite-rank operator $\Sigma_1$, the Bures map $A_P$ exists as a bounded positive operator,
       and the velocity field in \eqref{eq:feature-velocity} is well defined.
\end{enumerate}
\end{proposition}

Since the prescribed motion follows the Wasserstein geodesic towards the target, it is natural to  expect that flow started close to the target will remain well defined at all times. However, in practice, we  resort to (explicit) regularisation (Section~\ref{sec:ridge}) to (also) ensure well-posedness (Lemma~\ref{lem:ridge}); a more complete theory of stability along the flow is being developed in a companion paper \citep{santoro2026explicit}.

The feature velocity~\eqref{eq:feature-velocity} describes how points move in $\cH$, but our particles live in $\Rbb^d$. And, one cannot simply evolve them in feature space and map them back, as the resulting points in $\cH$ need not belong to the image of the feature map, and finding approximate pre-images is generally ill-posed. We therefore seek a velocity field on $\Rbb^d$ whose action on the features best matches the prescribed feature-space motion. This is the idea behind forward matching, which we describe next.

\subsection{Pulling back by forward matching}\label{sec:pullback}
We seek a velocity on $\mathbb{R}^d$ whose image under the differential of the feature map best matches the feature velocity $v_P$ of~\eqref{eq:feature-velocity}.
If a particle at $x$ moves with velocity $u\in\Rbb^d$, then, by the chain rule, its feature $\varphi(x)$ moves with velocity $D\varphi(x)u\in\cH$. Ideally, we would choose $u$ so that $D\varphi(x)u=v_P(\varphi(x))$. This is generally infeasible, since $v_P(\varphi(x))$ can point in any direction of $\cH$, whereas $D\varphi(x)u$ lies in the $d$-dimensional tangent space $\mathrm T_x:=\operatorname{ran}D\varphi(x)$. We therefore take the closest achievable match in $\cH$, that is, the solution of the pointwise least-squares problem
\begin{equation}\label{eq:fm}
b_P(x):=\operatorname*{arg\,min}_{u\in\Rbb^d}\big\|D\varphi(x)u-v_P(\varphi(x))\big\|^2.
\end{equation}
Since vectors are only pushed forward through $D\varphi(x)$, we call this \emph{forward matching}, and $b_P$ the \emph{particle velocity}. It is given by the following proposition, proved in Appendix~\ref{app:proofs}.

\begin{proposition}[Forward matching]\label{prop:pullback}
Assume $(\Phi)$ and $(G)$, and that $v_P$ is well defined, and let $x\in\Rbb^d$. The forward-matching problem~\eqref{eq:fm} has the unique solution
\begin{equation}\label{eq:particle-velocity}
b_P(x)=G(x)^{-1}w_P(x),\qquad w_P(x):=D\varphi(x)^*v_P(\varphi(x)).
\end{equation}
Moreover, $D\varphi(x)b_P(x)=\Pi_xv_P(\varphi(x))$, where $\Pi_x:=D\varphi(x)G(x)^{-1}D\varphi(x)^*$ is the orthogonal projection of $\cH$ onto the tangent space $\mathrm T_x$.
\end{proposition}

Note that by \eqref{eq:particle-velocity} we intend $w_{P,j}(x)=\langle\partial_j\varphi(x),v_P(\varphi(x))\rangle$.
Since the lifts of empirical distributions live in a finite-dimensional subspace of $\cH$, everything above reduces to linear algebra on kernel matrices: indeed, let $\ell_1,\dots,\ell_m$ be the particles and the training points, assumed distinct, and write $V$ for the span of their features. Denote
\[k_L(z):=\big(k(z,\ell_l)\big)_{l\le m},\qquad K_{LL}:=\big(k(\ell_i,\ell_j)\big)_{i,j\le m},\qquad\varphi_L(z):=K_{LL}^{-1/2}\,k_L(z)\in\Rbb^m.\] Here $K_{LL}$ is invertible for a strictly positive definite kernel such as the Gaussian one, and $\varphi_L(z)$ are the coordinates of the projection of $\varphi(z)$ on $V$ in an orthonormal basis. We identify $V$ with $\Rbb^m$ through these coordinates.
\begin{proposition}[Representer property]\label{prop:representer}
Assume $(\Phi)$ and $(G)$, let $P$ and $\Pbb_1$ be empirical distributions supported on $\ell_1,\dots,\ell_m$, and let $\gamma>0$.
\begin{enumerate}
\item[(i)] The lifted means and covariances are supported on $V$, and are represented by the empirical means $m_P,m_1\in\Rbb^m$ and covariances $\Sigma_P,\Sigma_1\in\Rbb^{m\times m}$ of $\varphi_L(x)$. The Bures map can be taken to be the identity on $V^\perp$, and is represented by an $m\times m$ matrix $A_{P,\gamma}$.
\item[(ii)] For every $z\in\Rbb^d$
 the particle velocity can be expressed as
\begin{equation}\label{eq:representer}
b_P(z)=G(z)^{-1}\sum_{l=1}^m\alpha_l(z)\nabla_z k(z,\ell_l),
\end{equation}
where $\alpha(z)=a_0+Ck_L(z)$, with $a_0=K_{LL}^{-1/2}[(m_1-m_P)-(A_{P,\gamma}-I)m_P]$ and ${C=K_{LL}^{-1/2}(A_{P,\gamma}-I)K_{LL}^{-1/2}}$.
Moreover, the feature velocity $v_P(\varphi(z))$ belongs to $V$, with coordinates $\mathbf v_P(z):=(m_1-m_P)+(A_{P,\gamma}-I)(\varphi_L(z)-m_P)$, so that the lifting ratio is $$\eta_P(z)=\|b_P(z)\|_{G(z)}^2/|\mathbf v_P(z)|^2.$$
\end{enumerate}
\end{proposition}

Consequently, the objective, the particle velocity and the lifting ratio depend on the particles and the training data only through $K_{LL}$, and on the evaluation point $z$ only through $k_L(z)$ and its gradient.
Thus, although the construction is formulated in a possibly infinite-dimensional space, its implementation requires only multivariate calculus. For the Gaussian kernel, the particle velocity takes a particularly simple form.

\begin{example}[RBF velocity]\label{ex:mixture}
Let $k=k_\sigma$ be the usual RBF kernel, so that $G=\sigma^{-2}I$ and $\sigma^2\nabla_zk_\sigma(z,\ell)=k_\sigma(z,\ell)(\ell-z)$. By Proposition~\ref{prop:representer}, for every $z\in\Rbb^d$,
\begin{equation}\label{eq:mixture}
b_P(z)=\sum_{l=1}^m\alpha_l(z)\,k_\sigma(z,\ell_l)\,(\ell_l-z),\qquad\eta_P(z)=\frac{\sigma^{-2}|b_P(z)|^2}{|\mathbf v_P(z)|^2}.
\end{equation}
\end{example}

In particular, a step of length $\tau$ maps
\[z\;\mapsto\;\Big(1-\sum_lw_l(z)\Big)z+\sum_lw_l(z)\,\ell_l,\qquad w_l(z)=\tau\,\alpha_l(z)\,k_\sigma(z,\ell_l),\]
so that $z$ moves towards or away from the points $\ell_l$, depending on the sign of each weight. The weights are proportional to the kernel similarity and modulated by $\alpha_l(z)$. If the Bures map is replaced by the identity, then $C=0$ and $\alpha_l$ is $1/n$ for a training point and $-1/N$ for a particle, which is precisely the MMD flow with the same kernel \citep{arbel2019maximum}, up to a rescaling of time. The covariance part of the lift makes the weights depend on $z$ through $k_L(z)$, allowing the flow to stretch or compress the cloud locally. Note that the exact flow-matching field for an empirical target has the same form, but with probability weights \citep{bertrand2025closed}.

\begin{remark}
       {The problem~\eqref{eq:fm} only makes sense if the derivatives of the feature map are elements of $\cH$, which is not automatic, and is part of Assumption~$(\Phi)$. For the canonical feature map, this is the derivative reproducing property of smooth kernels: $\partial_j\varphi(x)=\partial_{x_j}k(x,\cdot)$ belongs to $\cH$, and $\langle\partial_{x_j}k(x,\cdot),f\rangle=\partial_jf(x)$ for every $f\in\cH$ (Lemma~\ref{lem:deriv-reproducing}). The metric is then $G_{ij}(x)=\partial_{x_i}\partial_{y_j}k(x,y)|_{y=x}$, and $w_{P,j}(x)=\partial_jh(x)$ is a partial derivative, evaluated at $x$, of the function $h:=v_P(\varphi(x))\in\cH$.}
\end{remark}

\begin{figure}[t]
\centering
\includegraphics[width=\textwidth]{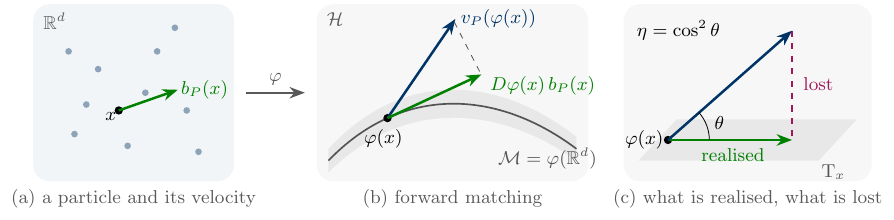}
 \caption{Forward matching and the lifting ratio. (a) A particle at $x$ moves with velocity $b_P(x)$. (b) Its feature $\varphi(x)$ moves along the embedded manifold $\cM=\varphi(\Rbb^d)$, with velocity $D\varphi(x)b_P(x)$, chosen by forward matching as the orthogonal projection of $v_P(\varphi(x))$ onto the tangent space. (c) The tangential component is realised, while the normal component is lost.}
\label{fig:projection}
\end{figure}

\paragraph{Riemannian interpretation and lifting ratio.}\label{sec:ratio} Forward matching has a simple geometric interpretation. The invertibility of $G(x)$ required in $(G)$ says that $\varphi$ is an immersion, so that, locally, the image $\cM=\varphi(\Rbb^d)$ is a $d$-dimensional submanifold
 of $\cH$ with tangent space $\mathrm T_x:=\operatorname{ran}D\varphi(x)$ at $\varphi(x)$.
 The inner product of $\cH$, restricted to $\mathrm T_x$ and read in the coordinates given by $\varphi$, is the Riemannian metric $G(x)$: $\langle D\varphi(x)u,D\varphi(x)w\rangle=u^\top G(x)w$, so that $D\varphi(x)$ is an isometry from $\Rbb^d$, equipped with $G(x)$, onto $\mathrm T_x$.

Writing $\|u\|_{G(x)}^2:=u^\top G(x)u$, forward matching therefore splits the prescribed displacement into a realised tangential part and a lost normal part,
\begin{equation}\label{eq:pythagoras}
\|v_P(\varphi(x))\|^2=\|b_P(x)\|_{G(x)}^2+\|(I-\Pi_x)v_P(\varphi(x))\|^2
\end{equation}
(Lemma~\ref{lem:projection}). Since any motion of a particle moves its feature within $\mathrm T_x$, no velocity field on $\Rbb^d$ can produce the normal part. For a translation-invariant kernel, the manifold is intrinsically flat, since $G$ is constant, but curved within $\cH$ (for the Gaussian kernel, for instance, it lies on the unit sphere, since $\|\varphi(x)\|^2=k(x,x)=1$).
We call
\begin{equation}\label{eq:etageom}
       \eta_P(x):=\frac{\|b_P(x)\|_{G(x)}^2}{\|v_P(\varphi(x))\|^2},\qquad \bar\eta(P):=\frac{\int\|b_P\|_G^2\,dP}{\int\|v_P(\varphi)\|^2\,dP}
\end{equation}
the \emph{lifting ratio} at $x$ and its average over the particles, weighted by the squared length of their prescribed displacements. By~\eqref{eq:pythagoras}, $\eta_P(x)=\cos^2\theta_P(x)\in[0,1]$, where $\theta_P(x)$ is the angle between the prescribed displacement of the feature of $x$ and the tangent space of the embedded data manifold at $\varphi(x)$.
The lifting ratio is thus the fraction of the squared feature velocity at $\varphi(x)$ that a motion of $x$ in $\Rbb^d$ can represent.
A lifting ratio of one means that the transport prescribed in $\cH$ can be carried out in $\Rbb^d$ without loss; a lifting ratio of zero means that the prescribed displacement is normal to the manifold, and the particle does not move.
For instance, a linear kernel has a flat feature manifold and a lifting ratio equal to one, but its lift only captures the mean and the covariance of the distribution. A characteristic kernel captures the whole distribution, at the cost of a curved feature manifold and a lifting ratio below one.
 Since the lifting ratio is below one in general, the particle velocity falls short of the transport needed to reach $\Pbb_1$ in a single pass, and the procedure has to be iterated.

\subsection{Iterative re-lifting: a gradient flow}\label{sec:gradflow}

\begin{figure}[t]
\centering
\includegraphics[width=.94\textwidth]{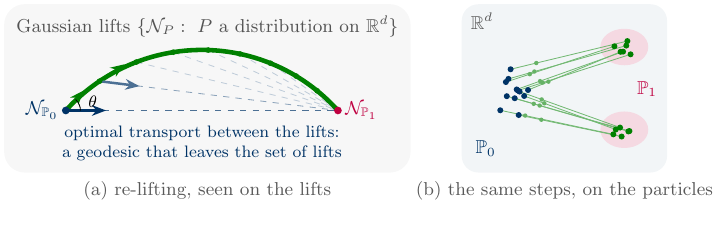}
\caption{Re-lifting. (a)  The optimal transport from the lift of the source to the lift of the target is a geodesic (dashed) that leaves the set of lifts. Each step of LGT follows the part of the initial velocity of the geodesic that the particles can realise (green, at an angle $\theta$; Figure~\ref{fig:projection}), reaches a new lift, and aims again at the target (faint dashed lines); the steps trace a path within the set of lifts. (b) The same steps on the particles, which move from the source towards the target.}
\label{fig:relift}
\end{figure}

A single forward-matched step does not carry the particles to the target, since the normal component of the prescribed displacement is lost. We therefore move the particles a little, lift their new distribution, compute a new optimal map from their current positions, and repeat (Figure~\ref{fig:relift}). We now show that this iterative scheme has a variational reading, and that the average lifting ratio determines its instantaneous rate of decay .

In continuous time, re-lifting after every step leads to the \emph{fitting flow}
\begin{equation}\label{eq:flow}
\dot X_\tau=b_{P_\tau}(X_\tau),\qquad P_\tau=\operatorname{Law}(X_\tau),\qquad X_0\sim\Pbb_0,
\end{equation}
or equivalently $\partial_\tau P_\tau+\nabla\cdot(P_\tau b_{P_\tau})=0$, in which the lift, the Bures map and the feature velocity are recomputed at every instant.

The average squared displacement prescribed to the features is exactly the transport cost between the lifts:
\begin{equation}\label{eq:energy}
\int\|v_P(\varphi)\|^2\,dP=\|m_1-m_P\|^2+\tr\big[(A_P-I)\Sigma_P(A_P-I)\big]=W_2^2(\cN_P,\cN_{\Pbb_1}).
\end{equation}
If the particles are moved by $X\mapsto X+tu(X)$, then, to first order in $t$, their features move by $t\delta$, with $\delta:=D\varphi(X)u(X)$, so that the lifted mean moves by $t\,\mathbb E\delta$ and the lifted covariance by $t\,\mathbb E[\delta\otimes (\varphi(X)-m_P)+(\varphi(X)-m_P)\otimes\delta]$.

Hence, the \emph{first variation} of $F_0(P) := \frac12W_2^2(\cN_P,\cN_{\Pbb_1})$ is
\begin{equation}\label{eq:firstvar}
\frac{d}{dt}F_0\big((\id+tu)_\#P\big)\Big|_{t=0}=\mathbb E\big\langle(m_P-m_1)+(I-A_P)(\varphi(X)-m_P),\delta\big\rangle=-\int\big\langle D\varphi^*v_P(\varphi),u\big\rangle\,dP.
\end{equation}
The Wasserstein gradient of the objective is therefore $-D\varphi^*v_P(\varphi)$, the prescribed displacement pulled back by the adjoint of the differential of the feature map. Consequently, the particle velocity $b_P=G^{-1}D\varphi^*v_P(\varphi)$ is the direction of steepest descent of the objective when displacements are measured in the Riemannian metric $G$. In other words,
\emph{the fitting flow~\eqref{eq:flow} is the Wasserstein gradient flow of the objective $F_0$ in the metric $G$}
and forward matching is thus also the optimal first-order step for decreasing the Wasserstein distance between the lifts. Note that, for the Gaussian kernel, $G=\sigma^{-2}I$, and this is the usual Euclidean gradient flow up to the change of time $\tau\mapsto\sigma^2\tau$.

\paragraph{Convergence rate and lifting ratio.}\label{sec:rate}
Along~\eqref{eq:flow}, it follows from~\eqref{eq:firstvar}, the definition of the lifting ratio and~\eqref{eq:energy} that
\begin{equation}\label{eq:rate}
       \frac{d}{d\tau}F_0(P_\tau)=-\int\|b_{P_\tau}\|_G^2\,dP_\tau=-\bar\eta(P_\tau)\int\|v_{P_\tau}(\varphi)\|^2\,dP_\tau=-2\,\bar\eta(P_\tau)\,F_0(P_\tau),
       \end{equation}
or, in integrated form,
$W_2^2\big(\cN_{P_\tau},\cN_{\Pbb_1}\big)=W_2^2\big(\cN_{\Pbb_0},\cN_{\Pbb_1}\big)\exp\Big(-2\int_0^\tau\bar\eta(P_s)\,ds\Big).
$
That is, the quantity we introduced to measure how much of the prescribed transport the data space can realise is also what drives the decrease of the Wasserstein objective:
        \emph{the lifting ratio is precisely the instantaneous rate of convergence of the method}.

\begin{remark}
       The identity~\eqref{eq:rate} also gives a geometric characterisation of stationary points:  the flow stalls with a positive objective exactly where $b_P=0$ almost everywhere, i.e., where the prescribed displacement is normal to the embedded data manifold at almost every particle.
\end{remark}

The only formal step above is the differentiation of the Bures--Wasserstein distance, which requires the Bures map to exist and depend smoothly on $P$ along the flow. For an empirical target, this is guaranteed as long as the flow stays sufficiently close to the target, in the sense of Proposition~\ref{prop:lift}(iii). To make the argument rigorous without this restriction, we add a ridge $\gamma$ to both lifted covariances and consider the regularised objective
\[
F_\gamma(P) := \tfrac12W_2^2\big(\mathcal{N}(m_P, \Sigma_P + \gamma I), \mathcal{N}(m_1, \Sigma_1 + \gamma I)\big),
\]
which ensures that the corresponding Bures map varies smoothly. In infinite dimension, where $\Sigma+\gamma I$ is not the covariance of a Gaussian measure, this definition is to be read as in~\eqref{eq:objective-ridge}.
\begin{proposition}[Energy, first variation and dissipation]\label{prop:firstvar}
Assume $(\Phi)$ and $\gamma>0$.
\begin{enumerate}
\item[(i)] $\displaystyle\int\|v_P(\varphi)\|^2\,dP=\|m_1-m_P\|^2+\tr\big[(A_{P,\gamma}-I)\Sigma_P(A_{P,\gamma}-I)\big]=2F_\gamma(P)-\gamma\|A_{P,\gamma}-I\|_\HS^2.$
\item[(ii)] For every $u\in L^2(P;\Rbb^d)$, $\displaystyle\frac{d}{dt}F_\gamma\big((\id+tu)_\#P\big)\Big|_{t=0}=-\int\big\langle D\varphi(x)^*v_P(\varphi(x)),u(x)\big\rangle\,dP(x).$
\item[(iii)] Assume moreover $(G)$ with $\vartheta:=\sup_x\|G(x)^{-1}\|<\infty$, and let $P_\tau=(\Phi_\tau)_\#\Pbb_0$, where $\Phi_\tau(x)$ solves $\partial_\tau\Phi_\tau(x)=b_{P_\tau}(\Phi_\tau(x))$ with $\Phi_0(x)=x$, and $\tau\mapsto b_{P_\tau}(\Phi_\tau(x))$ is Lipschitz, uniformly in $x$. Then $\tau\mapsto F_\gamma(P_\tau)$ is differentiable and
\begin{equation}\label{eq:dissip}
\frac{d}{d\tau}F_\gamma(P_\tau)=-\int\|b_{P_\tau}\|_G^2\,dP_\tau=-2\,\bar\eta(P_\tau)\,\varepsilon(P_\tau)\,F_\gamma(P_\tau),
\end{equation}
where $\varepsilon(P):=1-\gamma\|A_{P,\gamma}-I\|_\HS^2/(2F_\gamma(P))\in[0,1]$.
\end{enumerate}
\end{proposition}

\begin{remark}\label{rk:outline-conv}
The identity~\eqref{eq:rate} does not by itself guarantee convergence, since the lifting ratio may approach zero. More importantly, convergence to the empirical target would amount to memorisation.  We therefore regularise the flow explicitly, rather than running it to convergence; this is the focus of the next Section~\ref{sec:outline}. The well-posedness, convergence and generalisation properties of the flow are studied in a companion paper in preparation \citep{santoro2026explicit}.
\end{remark}

\section{Explicit regularisation of the empirical flow}\label{sec:outline}

 In practice, the target is the empirical distribution $\hat\Pbb_1$ of the training sample $y_1,\dots,y_n$, and the particles are a cloud $x_1,\dots,x_N$ of draws from the source $\Pbb_0$. The discrete flow moves this cloud, the \emph{fitted particles}, and stores at every step the coefficients that define the velocity at every point of $\Rbb^d$. A new sample is then generated by drawing $z\sim\Pbb_0$ and applying the stored steps in order; we call such points \emph{fresh particles}. LGT thus keeps the structure of flow-based generative models, a stored velocity field applied to fresh noise, but replaces the training of the field by an explicit construction.

 With a characteristic kernel, the objective that LGT decreases vanishes only at the empirical distribution of the training sample (Proposition~\ref{prop:lift}). As a direct consequence, the unregularised fitting flow \emph{memorises} rather than generalises, much like exact flow matching \citep{scarvelis2025closed,bertrand2025closed}. The construction of LGT can, however, be regularised \emph{explicitly} at several levels, as we describe next.

\paragraph{Early stopping.}\label{sec:stopping} The simplest way to avoid copying the training set is to stop the flow early. The number of stored steps applied at generation is a parameter of the method. Since the minimiser of the objective is the training set,
we select the stopping time on held-out data, under a rule that excludes checkpoints whose samples are closer to the training set than unseen data are.
Since in practice we let the kernel evolve along the flow (see the paragraph on representation below), stopping earlier also means stopping at a coarser scale. Unlike the early stopping of an optimiser, this acts directly on the flow.

\paragraph{Random projections: Nystr\"om features.}\label{sec:nystrom} Running LGT exactly requires Gram matrices of size $N+n$ at every step, which is too costly. Instead, before every step we draw $m$ landmarks $L=(\ell_1,\dots,\ell_m)$ from the training sample, and use the Nystr\"om features $\varphi_L(x)=K_{LL}^{-1/2}\,k_L(x)$ \citep{williams2001using}, that is, the coordinates of the projection $\Pi_L\varphi(x)$ of the feature of $x$ on the span of the features of the landmarks (see Example~\ref{ex:mixture}).
With the landmarks fixed, this is LGT for a finite-rank kernel, to which our method applies verbatim, with a projected objective
$F_L(P):=\tfrac12W_2^2\big((\Pi_L)_\#\cN_P,(\Pi_L)_\#\cN_{\Pbb_1}\big)\le F_0(P)$. With landmarks drawn afresh at every step, independently of the particles, the expected step is the direction of steepest descent of the averaged objective $\bar F(P):=\mathbb E_L\,F_L(P)$. In other words, \emph{LGT with fresh landmarks is a stochastic gradient method in the Wasserstein sense} \citep{robbins1951stochastic}, in which the set of landmarks plays the role of a mini-batch.
Unlike a mini-batch objective, however, the projected objective is a lower bound for $F_0$ rather than an unbiased estimate of it, in the spirit of sliced Wasserstein distances \citep{rabin2011wasserstein,bonneel2015sliced,liutkus2019sliced}.

Fresh landmarks regularise the flow in two ways: they limit the resolution at which the training sample is fitted, and they remove the part of the exact objective that singles out the training points. In practice, we found that both the rank and the rate at which the landmarks are refreshed matter. This recalls the regularising effect of Nystr\"om subsampling in kernel ridge regression \citep{rudi2015less}, although we have no corresponding result for LGT.

\paragraph{Ridge and entropic regularisation.}\label{sec:ridge} Finally, the transport path can be regularised directly, by a Tikhonov (ridge) or an entropic penalty. In the simplest version, we add a ridge $\gamma\ge0$ to both covariances of the lifts. Writing $\Sigma^\gamma:=\Sigma+\gamma I$, we let $A_{P, \gamma}$ be the positive solution of $A\Sigma_P^\gamma A=\Sigma_1^\gamma$, and replace $F_0$ by
\begin{equation}\label{eq:objective-ridge}
F_\gamma(P):=\tfrac12\|m_P-m_1\|^2+\tfrac12\Big(\tr\Sigma_P+\tr\Sigma_1-2\tr\Big[\big((\Sigma_P^\gamma)^{1/2}\Sigma_1^\gamma(\Sigma_P^\gamma)^{1/2}\big)^{1/2}-\gamma I\Big]\Big).
\end{equation}
For $\gamma>0$, this construction is well defined (Lemma~\ref{lem:ridge}), and the distribution of the fresh particles keeps a density, which intuitively works against memorisation.
The ridge regularises the whitening as in Tikhonov regularisation. In the directions in which both lifted covariances are small compared with $\gamma$, $A_{P, \gamma}$ is close to the identity, so that only the means are transported. As $\gamma\to\infty$, LGT becomes the means-only flow, that is, the MMD flow. Replacing the transport cost by its entropic counterpart, the Sinkhorn divergence \citep{feydy2019interpolating}, has a similar effect: indeed, between Gaussian measures, the entropic transport is still explicit \citep{janati2020entropic,minh2023entropic}, and a ridge $\gamma$ acts as an entropic penalty of size $2\gamma$ in directions of small variance, and both reduce to the Bures map in directions of large variance. The two behaved alike in all our comparisons (Appendix~\ref{app:ridge}).

\paragraph{Inductive bias and representation.}\label{sec:kernels}
The construction of LGT allows for any kernel and feature map satisfying $(\Phi)$ and $(G)$, and separates the \emph{representation} from the \emph{transport}. The representation, that is, the kernel and the coordinates on which it acts, sets which samples count as similar, and hence which structure of the data the lift captures (its inductive bias); it can be designed by hand or learned, in a black-box fashion if need be. The transport keeps the same closed form whatever the representation, and so do the variational interpretation and the rate identity of Section~\ref{sec:gradflow}, with the metric induced by the kernel. In other words, \emph{changing the representation changes the geometry of the embedded data manifold, and hence the lifting ratio, but not the algorithm}. In neural generative models, by contrast, the representation and the transport are learned together, by one network; latent generative models separate them to some extent, by learning an autoencoder and then a generative model of its codes \citep{rombach2022high}.
A key distinctive aspect of LGT is that the representation need not stay fixed along the flow.%

\subsection{The algorithm}\label{sec:algorithm}\label{sec:explicit}

Algorithm~\ref{alg:lgt} summarises the procedure for a family of feature maps $\varphi_\theta$, with kernels $k_\theta$ and metrics $G_\theta$, and a schedule $\theta_1,\dots,\theta_J$ of their parameters (for instance: for the Gaussian kernel, $\theta$ is the bandwidth; for a patch kernel, also the size of the patches; for a learned representation, the weights of the network).
Fitting moves the cloud of fitted particles through the stages of the schedule and stores the velocity and the step size at every step, so that the generative model is an explicit composition of the stored steps. Generation then applies these steps to fresh noise.

\begin{algorithm}[h!]
\caption{Lifted Gaussian Transport with Nystr\"om features}\label{alg:lgt}
\textbf{Input:} training sample $y_1,\dots,y_n$; source distribution $\Pbb_0$; feature maps $\varphi_{\theta_1},\dots,\varphi_{\theta_J}$; steps per stage $K$; number of landmarks $m$; ridge $\gamma$.\\
\textbf{Fitting.} Draw $x_1,\dots,x_N\sim\Pbb_0$. For $j=1,\dots,J$ and $k=1,\dots,K$:
\begin{enumerate}
\item draw landmarks $L=(\ell_1,\dots,\ell_m)$ from the training sample and form the Nystr\"om features $\varphi_L$ of $k_{\theta_j}$;
\item lift: compute the mean and (regularised) covariance of $(\varphi_L(x_i))_{i\le N}$ and of $(\varphi_L(y_i))_{i\le n}$;
\item transport: compute the Bures map $A$ between the two lifts, and the coefficients $a_0$ and $C$ of Proposition~\ref{prop:representer};
\item pull back: compute $b(x_i)=G_{\theta_j}(x_i)^{-1}\sum_{l\le m}\alpha_l(x_i)\nabla_xk_{\theta_j}(x_i,\ell_l)$ by~\eqref{eq:representer} for all $i$;
\item choose $\tau$ by backtracking on the objective, set $x_i\leftarrow x_i+\tau\,b(x_i)$, and store $(\theta_j,L,a_0,C,\tau)$.
\end{enumerate}
\textbf{Generation.} Draw $z\sim\Pbb_0$; for each stored step in order, set $z\leftarrow z+\tau\,b(z)$ with $b$ given by~\eqref{eq:representer}.

\end{algorithm}

For the given kernel, one step then costs $O(m(n+N)d)$ for the kernel evaluations, $O(m^2(n+N))$ operations for the two covariances and $O(m^3)$ for the eigendecompositions, while generating one sample costs $O(md+m^2)$ per stored step.
 Further details are given in Appendix~\ref{app:impl}.

\section{Experiments}\label{sec:experiments}

We test LGT on the QMNIST dataset of handwritten digits \citep{yadav2019cold}, which are $28\times28$ grey-scale images ($d=784$). We consider the digit 3 alone, with 9{,}000 training images, and all ten digits, with 20{,}000 training images.
We consider performance both in both pixel space and in the latent space of an autoencoder. As baselines, we consider a U-Net, trained by flow matching and as a diffusion model, a multilayer perceptron trained by flow matching on the codes of an autoencoder, a variational autoencoder (VAE) \citep{kingma2014auto}, and a Gaussian mixture on the codes as control.

Samples are scored by the Fr\'echet distance \citep{heusel2017gans} between Gaussian fits in the features of a LeNet classifier \citep{lecun1998gradient}, which we denote by FD, and by precision and recall \citep{kynkaanniemi2019improved}. We also report the rate of \emph{close copies}, which are samples closer to a training image than $95\%$ of held-out images are, and of \emph{memorised} samples, which are much closer to their nearest training image than to the second nearest \citep{yoon2023diffusion,gu2025memorization}.
We report means over five seeds, and computational costs on one NVIDIA H100 (the wall-clock time of fitting up to the selected checkpoint, and the mean time of running one configuration of a grid to its end, which sets the cost of tuning).
For every method, the checkpoint and the configuration are selected by FD on validation data, among those that pass a \emph{copy rule}: the samples must not be closer to the training set than held-out images are, and at most $10\%$ of them may be close copies (see appendix).

The thresholds of the rule and the grids are given in Appendix~\ref{app:exp}.
 Table~\ref{tab:main} gives the test scores of LGT with its best patch kernel and on codes, together with the baselines, and Table~\ref{tab:full} in Appendix~\ref{app:exp} those of every kernel. Figure~\ref{fig:time} shows, for ten digits, the validation FD of LGT, the U-Nets and the Gaussian mixture against the time spent fitting them.

\begin{table}[h]
\centering
\small
\begin{adjustbox}{max width=\linewidth}\begin{tabular}{lccccrr}
\toprule
  & FD & Precision & Recall & Close copies & Fit (s) & Per config.\ (s) \\
\midrule
\multicolumn{7}{l}{\textbf{Digit 3}} \\
Real training images & $1.8$ & $0.944$ & $0.937$ & -- & & \\
\addlinespace[2pt]
\multicolumn{7}{l}{\emph{Pixel space}} \\
\quad LGT (pixel) & $3.5\pm0.7$ & $0.917$ & $0.943$ & $5.5\%$ & $35.9$ & $56$ \\
\quad U-Net, flow matching & $4.4\pm0.7$ & $0.959$ & $0.919$ & $3.6\%$ & $1{,}733$ & $2{,}196$ \\
\quad U-Net, diffusion & $2.7\pm0.5$ & $0.942$ & $0.935$ & $3.8\%$ & $484$ & $1{,}279$ \\
\addlinespace[2pt]
\multicolumn{7}{l}{\emph{Autoencoder codes}} \\
\quad LGT (latent) & $3.2\pm0.5$ & $0.965$ & $0.913$ & $10.5\%$ & $13$ & $18$ \\
\quad Gaussian mixture & $3.1\pm0.4$ & $0.969$ & $0.903$ & $12.1\%$ & $29$ & $21$ \\
\quad Flow matching, MLP & $3.0\pm0.2$ & $0.964$ & $0.914$ & $10.7\%$ & $92$ & $120$ \\
\quad VAE & $7.9\pm1.5$ & $0.968$ & $0.872$ & $6.3\%$ & $85$ & $62$ \\
\midrule
\multicolumn{7}{l}{\textbf{Ten digits}} \\
Real training images & $5.6$ & $0.954$ & $0.948$ & -- & & \\
\addlinespace[2pt]
\multicolumn{7}{l}{\emph{Pixel space}} \\
\quad LGT (pixel) & $8.5\pm0.5$ & $0.891$ & $0.968$ & $8.6\%$ & $38$ & $53$ \\
\quad U-Net, flow matching & $6.0\pm0.1$ & $0.929$ & $0.956$ & $3.7\%$ & $4{,}674$ & $3{,}308$ \\
\quad U-Net, diffusion & $6.1\pm0.5$ & $0.924$ & $0.965$ & $4.6\%$ & $2{,}183$ & $2{,}702$ \\
\addlinespace[2pt]
\multicolumn{7}{l}{\emph{Autoencoder codes}} \\
\quad LGT (latent) & $6.5\pm1.0$ & $0.932$ & $0.958$ & $6.9\%$ & $25$ & $27$ \\
\quad Gaussian mixture & $8.9\pm1.7$ & $0.964$ & $0.927$ & $7.1\%$ & $45$ & $31$ \\
\quad Flow matching, MLP & $6.2\pm0.7$ & $0.955$ & $0.945$ & $6.7\%$ & $217$ & $326$ \\
\quad VAE & $83.2\pm0.4$ & $0.903$ & $0.901$ & $2.8\%$ & $222$ & $196$ \\
\bottomrule
\end{tabular}\end{adjustbox}
\caption{Test FD (mean $\pm$ standard deviation) over five seeds, precision, recall and rate of close copies, and wall-clock seconds on one H100 to fit the selected checkpoint (Fit) and, on average, to run one configuration of the grid to its end (Per config.). LGT (pixel) uses the patch kernel of best validation FD, $5\times5$ patches on digit 3 and the coarse-to-fine patch kernel on ten digits, and LGT (latent) a Gaussian kernel on the codes of an autoencoder.
}
\label{tab:main}
\end{table}

\begin{figure}[h]
\centering
\includegraphics[width=.85\textwidth]{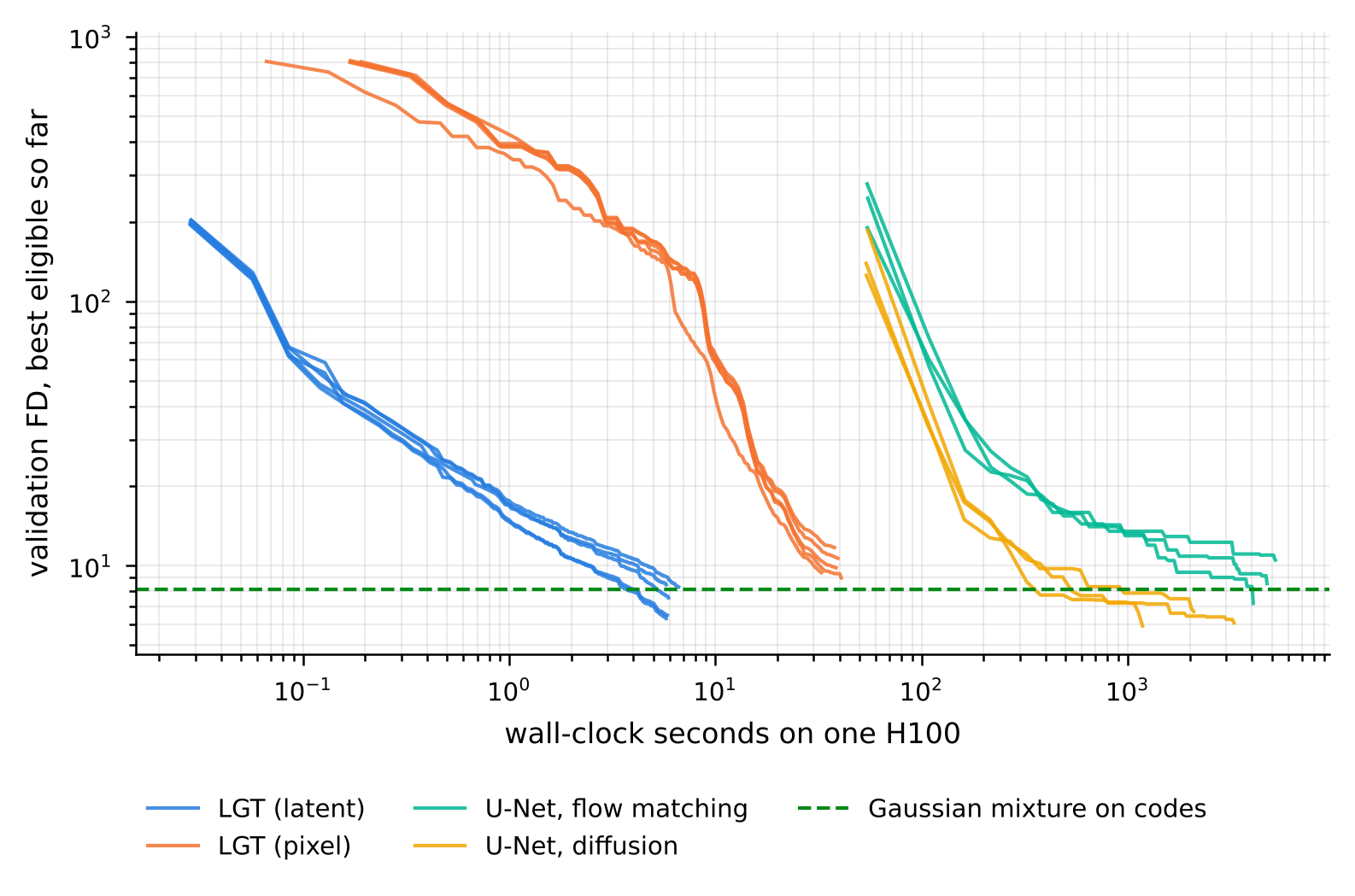}
\caption{Ten digits: validation FD of the best checkpoint accepted by the copy rule so far, against the wall-clock time spent fitting the selected configuration on one H100, one line per seed, ending at the selected checkpoint (Fit in Table~\ref{tab:main}, which for LGT (latent) also includes the $19$ seconds of training the autoencoder). LGT (pixel) uses the coarse-to-fine patch kernel, and LGT (latent) a Gaussian kernel on the codes. Dashed line: the Gaussian mixture on codes, fitted in seconds, at the median over seeds of its selected validation FD.
}
\label{fig:time}
\end{figure}

\begin{figure}[h]
\centering
\includegraphics[width=.47\textwidth]{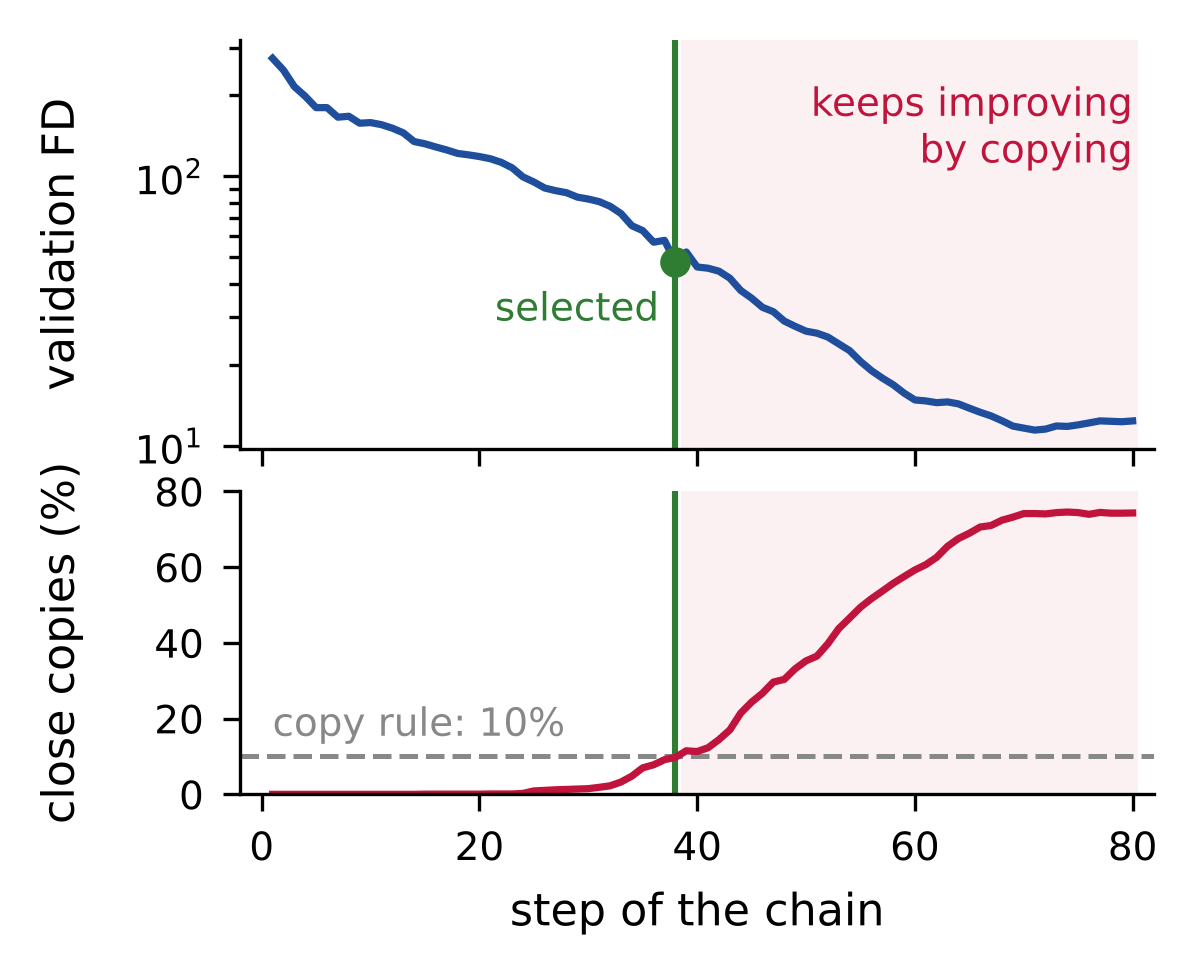}\hfill
\includegraphics[width=.51\textwidth]{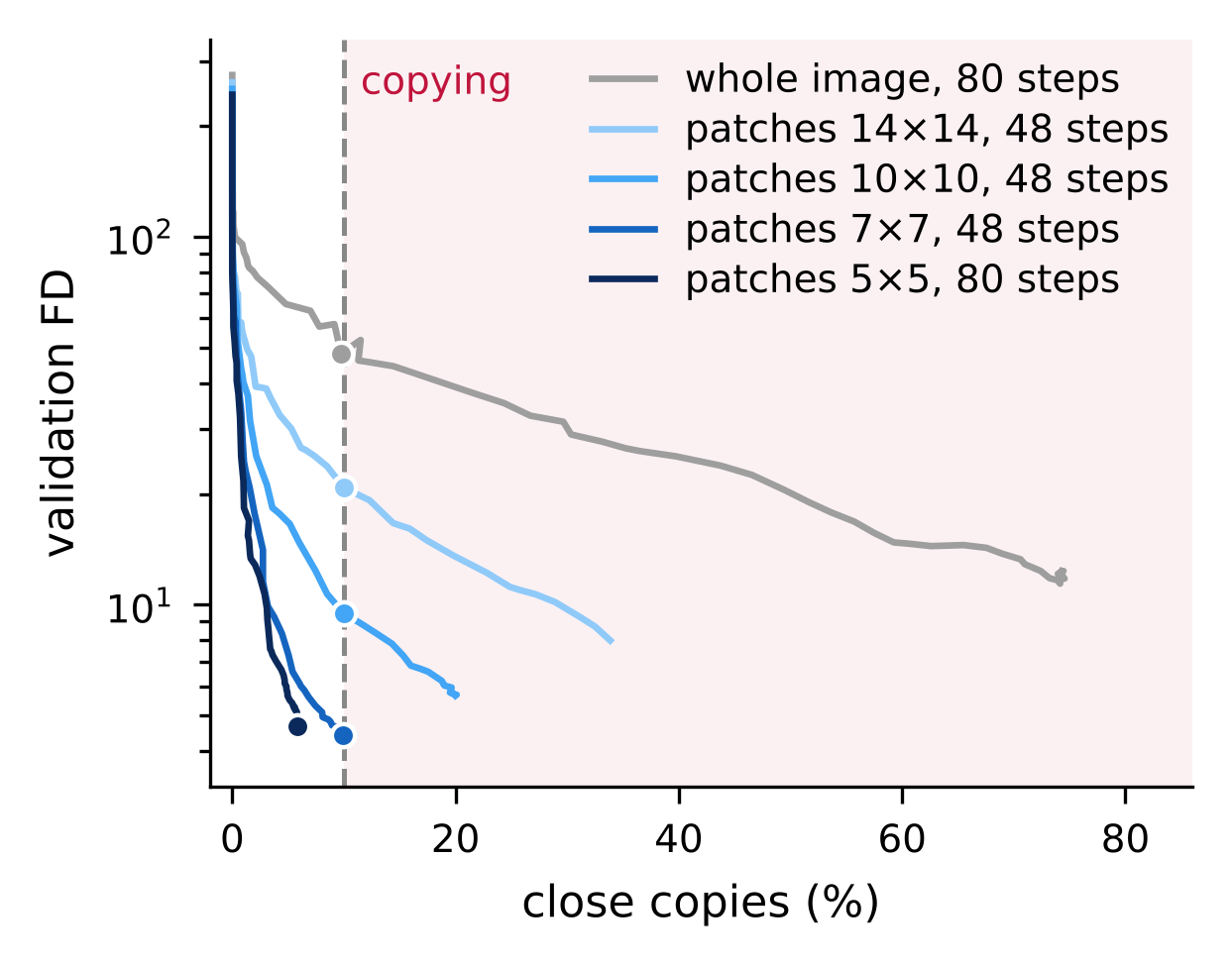}
\caption{Digit 3 in pixels, seed 0, validation data. Left: validation FD and rate of close copies along the chain selected with the whole-image kernel; the vertical line is the checkpoint selected by the copy rule. Right: for each kernel, the chain of the configuration selected, run to its end and drawn step by step as a path in the plane of close copies and validation FD; dots are the selected checkpoints, and the shaded region is excluded by the rule.}
\label{fig:stopping}
\end{figure}

We consider kernels both in pixel space and in a latent space. In pixel space, we use the Gaussian kernel on whole images and patch kernels (i.e., of the form $k(x,y)=\frac1Q\sum_{q=1}^Qk_\sigma(x_{[q]},y_{[q]})$ where  $x_{[q]}$ is the restriction to the $q$-th given patch). In the latent space of a convolutional autoencoder trained for reconstruction only, LGT uses a Gaussian kernel on the codes.

LGT and flow matching start from the Gaussian distribution with the mean and covariance of the training images (or of their codes, in a latent space).
 Flow matching regresses a U-Net \citep{ronneberger2015unet} on the velocity of straight lines between independent source and data draws \citep{lipman2023flow,liu2023flow}.
We also train the same U-Net as a denoising diffusion model \citep{ho2020denoising}, from its standard source $\cN(0,I)$, and sample it with 50 steps of DDIM \citep{song2021denoising}. Both U-Nets are tuned over their width and learning rate (Appendix~\ref{app:exp}). On the codes, a multilayer perceptron (MLP) is trained by flow matching and tuned over the same two hyperparameters; against it, only the generator differs from LGT.
The VAE draws its codes from $\cN(0,I)$, and is tuned over the dimension of its codes and the weight of its Kullback--Leibler term.
As a control, we fit a Gaussian mixture to the codes of an autoencoder and decode its samples, as in regularised autoencoders \citep{ghosh2020variational},  which measures how much of the latent space quality is due to the autoencoder alone.

\paragraph{Latent and  pixel space representation.} With the Gaussian kernel on whole images, LGT performs poorly (test FD $59.3$ on digit~3) (note that, along the fitting chain, the validation FD keeps decreasing even after close copies begin to appear, around step~21, whereas running the chain to completion brings the FD down to $12.3$ at the cost of $74\%$ close copies; see Figure~\ref{fig:stopping}, left). Ridge and entropic regularisation improve this setting modestly (by $8.0$ FD for the ridge), but it is the changing of the kernel that has a much larger effect (Figure~\ref{fig:stopping}, right): local patch kernels bring it down to $3.5$ with overlapping $5\times5$ patches, with $5.5\%$ close copies, comparable to the rate for held-out images. On ten digits, $7\times7$ patches give an FD of $10.5$, improved to $8.5$ by a coarse-to-fine schedule that progressively reduces the patch size.

A Gaussian kernel on autoencoder codes gives LGT its best overall results: $3.2\pm0.5$ on digit~3 and $6.5\pm1.0$ on ten digits. On the latter, LGT improves on a Gaussian mixture fitted to the same codes ($8.9\pm1.7$) and is level with flow matching on the same codes ($6.2\pm0.7$).

\paragraph{Comparison with neural baselines.} In pixel space, the configurations of LGT that we tried remain marginally behind the tuned U-Nets overall. On digit~3, the $5\times5$ patch kernel is competitive with flow matching ($3.5\pm0.7$ against $4.4\pm0.7$), but not with diffusion ($2.7\pm0.5$); on ten digits, both networks score around $6$, against $8.5$ for the coarse-to-fine patch kernel. On codes, the relevant comparison is with flow matching on the same codes, since only the generator differs. On digit~3, LGT, flow matching and the Gaussian mixture are level ($3.2\pm0.5$, $3.0\pm0.2$ and $3.1\pm0.4$); on ten digits, LGT ($6.5\pm1.0$) is level with flow matching ($6.2\pm0.7$) within the spread across seeds. In pixel space, LGT obtains its results at a much lower cost: it reaches its selected checkpoint in at most $74$ seconds and runs one configuration to its end in at most $66$, whereas the U-Nets require $8$--$78$ minutes to reach their selected checkpoints and $21$--$55$ minutes per configuration. On codes, where the networks are small, the gap narrows but remains large: LGT fits in $13$ and $25$ seconds against $92$ and $217$ for flow matching, and runs one configuration in $18$ and $27$ seconds against $120$ and $326$, the training of the autoencoder included. On the other hand, in pixel space the selected LGT checkpoints have more close copies than the U-Nets ($5.5\%$ and $8.6\%$, against $3.6$--$4.6\%$), and a small fraction of their samples are still classified as memorised; on codes, LGT and flow matching on the same codes have similar rates of close copies, near those of decoded test codes.

\begin{figure}[p]
\centering
\includegraphics[width=.95\textwidth]{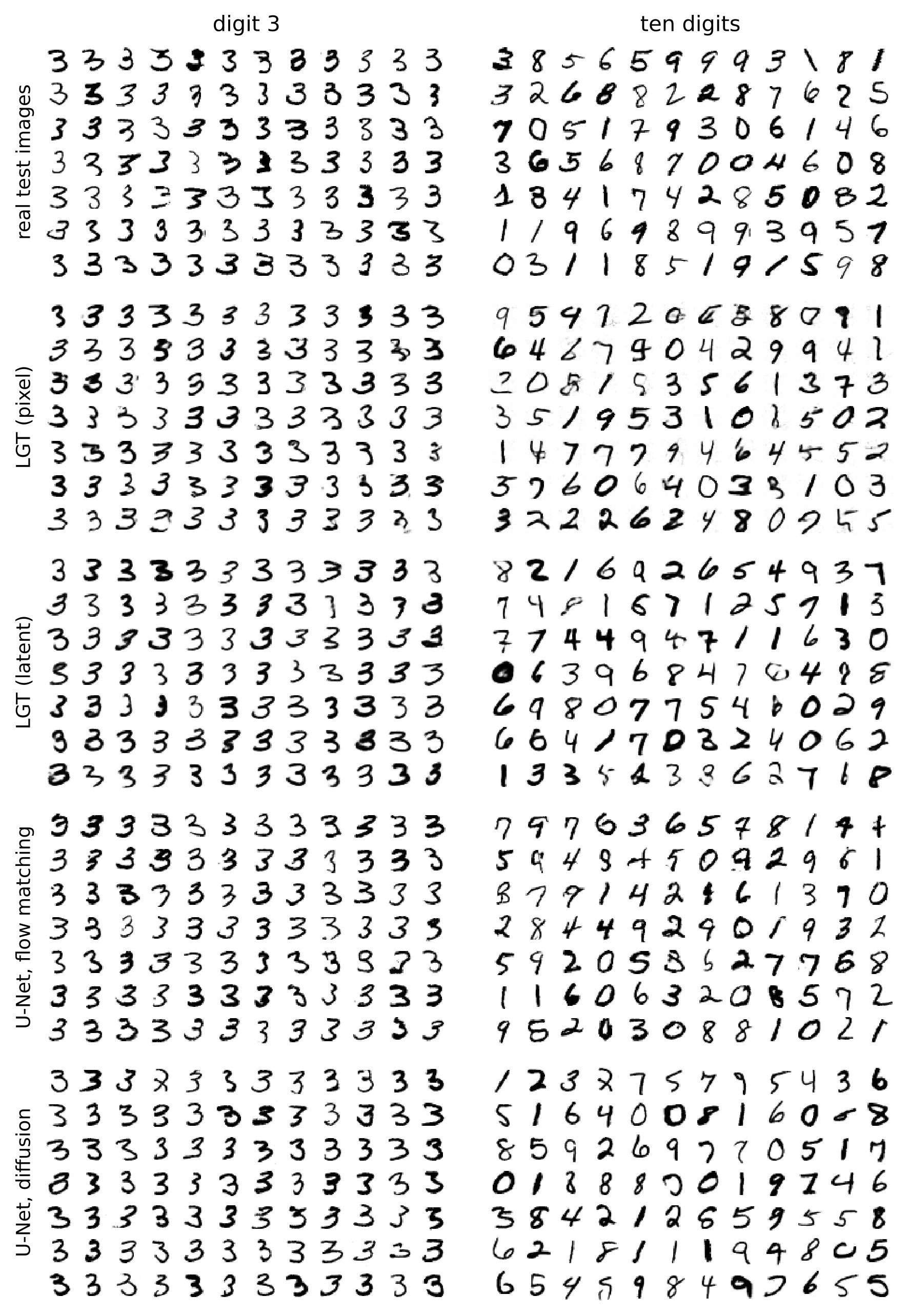}
\caption{The first test-time samples of seed 0, uncurated, for digit 3 (left) and ten digits (right), below real test images. LGT (pixel) and LGT (latent) are the selections of Table~\ref{tab:main}: in pixel space, $5\times5$ patches for digit 3 and the coarse-to-fine patch kernel for ten digits. U-Nets: the tuned networks, with 128 steps for flow matching and 50 DDIM steps for diffusion.}
\label{fig:samples}
\end{figure}

\clearpage

\section{Discussion}\label{sec:discussion}

Lifted Gaussian Transport (LGT) builds a generative flow from the Bures–Wasserstein geometry of kernel Gaussian embeddings. The source and target distributions are lifted to Gaussian measures on an RKHS, where their optimal transport is explicit; forward matching then projects the prescribed displacement onto the tangent space of the embedded data manifold, and iteratively recomputing the lift yields a Wasserstein gradient flow. The lifting ratio quantifies how much of the displacement can be realised in the data space, and it determines the instantaneous rate of decay of the transport objective. This relation holds formally for the exact flow, and rigorously, with an explicit correction factor, for its regularised counterpart. The resulting velocity field is available in closed form and can be computed efficiently.

With an empirical target, however, the unregularised flow tends to reproduce the training set. LGT is therefore explicitly regularised with  Nyström landmarks, ridge/entropic penalties, and early stopping, whose effect can be interpreted, tuned and analysed.

The representation on which the kernel acts can be designed or learned independently of the transport, which retains its closed form. Our experiments on handwritten digits illustrate the potential of the method. LGT approaches the performance of tuned neural baselines at a fraction of their fitting cost, though the choice of representation is decisive.

The well-posedness, convergence and generalisation of the flow are studied in a companion paper \cite{santoro2026explicit}. The choice and role of kernels schedules call for a more principled understanding. For learned representations, a natural objective would be to preserve the ability of the lift to distinguish distributions while keeping the lifting ratio large. And, it remains to be explored  whether LGT scales to richer and more complex data.

More broadly, LGT opens a path towards a novel and possibly more tractable understanding of how regularisation governs generalisation in flow-based generative models.

\appendix

\section{Proofs}\label{app:proofs}

We first collect auxiliary lemmas on lifts, Bures maps and the feature map, and then prove the propositions of Sections~\ref{sec:method} and~\ref{sec:outline}.

\begin{lemma}[The lift]\label{lem:lift}
Let $P,P'\in\cP(\Rbb^d)$. (i) $m_P$ and $\Sigma_P$ are well defined (Bochner integrals), $\|m_P\|\le\kappa_0$, $\Sigma_P$ is positive and trace class with $\tr\Sigma_P=\int\|\varphi-m_P\|^2dP\le\kappa_0^2$, and $\|\varphi(x)-m_P\|\le2\kappa_0$. (ii) For every coupling $\pi$ of $(P,P')$ and $p\in\{1,2,\infty\}$,
\begin{gather*}\|m_P-m_{P'}\|\le\kappa_1\!\int|x-x'|\,d\pi,\\\|\Sigma_P-\Sigma_{P'}\|_p\le4\kappa_0\kappa_1\!\int|x-x'|\,d\pi.\end{gather*}
\end{lemma}

\begin{proof}
(i) $\varphi$ is continuous and bounded and $\cH$ is separable, so $\varphi$ and $\varphi\otimes\varphi$ are Bochner integrable (the latter in trace norm, $\|\varphi\otimes\varphi\|_1=\|\varphi\|^2\le\kappa_0^2$). $\Sigma_P=\int\varphi\otimes\varphi\,dP-m_P\otimes m_P$ and $\tr\Sigma_P=\int\|\varphi\|^2dP-\|m_P\|^2\le\kappa_0^2$. (ii) $\|\varphi(x)-\varphi(x')\|\le\kappa_1|x-x'|$ gives the first bound. For the second, $a\otimes a-b\otimes b=(a-b)\otimes a+b\otimes(a-b)$ gives $\|\varphi(x)\otimes\varphi(x)-\varphi(x')\otimes\varphi(x')\|_p\le2\kappa_0\kappa_1|x-x'|$ and $\|m_P\otimes m_P-m_{P'}\otimes m_{P'}\|_p\le2\kappa_0\|m_P-m_{P'}\|$; integrate against $\pi$ and add.
\end{proof}

For $0<c\le C$ let $\mathcal S(c,C)$ be the set of bounded self-adjoint operators $S$ on a real separable Hilbert space with $cI\le S\le CI$, and put
\[L_T(c,C):=\frac{C}{2c^2},\qquad L_S(c,C):=\frac{C^2}{2c^3}.\]

\begin{lemma}[Bures map: existence, bounds, Lipschitz dependence]\label{lem:bures}
Let $S,T,S',T'\in\mathcal S(c,C)$. (i) There is a unique positive bounded self-adjoint $A$ with $ASA=T$, namely $A=A(S,T):=S^{-1/2}(S^{1/2}TS^{1/2})^{1/2}S^{-1/2}$. (ii) $(c/C)^{1/2}I\le A\le(C/c)^{1/2}I$. (iii) With $A'=A(S',T')$ and $p\in\{1,2,\infty\}$,
\[\|A-A'\|_p\le L_T(c,C)\,\|T-T'\|_p+L_S(c,C)\,\|S-S'\|_p,\]
where the left side is finite whenever the right side is. In particular $\|A(S,T)-I\|_p\le L_T(c,C)\|T-S\|_p$.
\end{lemma}

\begin{proof}
(i) Let $R:=(S^{1/2}TS^{1/2})^{1/2}$ and $A:=S^{-1/2}RS^{-1/2}\ge0$; then $ASA=S^{-1/2}R^2S^{-1/2}=T$. If $A_1\ge0$ is bounded with $A_1SA_1=T$, then $S^{1/2}A_1S^{1/2}\ge0$ and $(S^{1/2}A_1S^{1/2})^2=S^{1/2}TS^{1/2}$, so $S^{1/2}A_1S^{1/2}=R$ by uniqueness of positive square roots, i.e.\ $A_1=A$. (ii) $cS\le R^2\le CS$ and operator monotonicity of the square root give $c^{1/2}S^{1/2}\le R\le C^{1/2}S^{1/2}$, hence $c^{1/2}S^{-1/2}\le A\le C^{1/2}S^{-1/2}$, and $C^{-1/2}\le S^{-1/2}\le c^{-1/2}$. Also $R\ge c^{1/2}S^{1/2}\ge cI$. (iii) Put $\Delta:=A-A'$, $X:=SA$, $Y:=A'S'$. A direct expansion using $ASA=T$, $A'S'A'=T'$ gives the Sylvester equation
\[\Delta X+Y\Delta=(A-A')SA+A'S'(A-A')=(T-T')-A'(S-S')A=:E.\]
Since $X=S^{1/2}RS^{-1/2}$, $e^{-tX}=S^{1/2}e^{-tR}S^{-1/2}$ and $\|e^{-tX}\|\le(C/c)^{1/2}e^{-ct}$; likewise $Y=S'^{-1/2}R'S'^{1/2}$ with $R'\ge cI$ and $\|e^{-tY}\|\le(C/c)^{1/2}e^{-ct}$. Hence $\frac{d}{dt}\big(e^{-tY}\Delta e^{-tX}\big)=-e^{-tY}Ee^{-tX}$, and integrating over $[0,\infty)$ (the boundary term at infinity vanishes) $\Delta=\int_0^\infty e^{-tY}Ee^{-tX}dt$. If $\|E\|_p<\infty$ the integrand is continuous in $\|\cdot\|_p$ and $\|\Delta\|_p\le\frac{C}{c}\cdot\frac1{2c}\|E\|_p$, while $\|E\|_p\le\|T-T'\|_p+\|A'\|\|A\|\|S-S'\|_p\le\|T-T'\|_p+\frac Cc\|S-S'\|_p$ by (ii). The last claim is the case $(S',T')=(S,S)$, for which $A'=I$.
\end{proof}

\begin{lemma}[The Bures functional]\label{lem:functional}
Let $\gamma\ge0$ and let $\Sigma_1,\Sigma_1',\Sigma_2$ be positive trace-class operators such that $S:=\Sigma_1+\gamma I$, $S':=\Sigma_1'+\gamma I$, $T:=\Sigma_2+\gamma I$ belong to $\mathcal S(c,C)$ for some $0<c\le C$ (if $\gamma>0$ one may take $c=\gamma$; if $\gamma=0$ this forces $\dim\cH<\infty$). Let $A=A(S,T)$, $A'=A(S',T)$, and $d_\gamma(\Sigma,\Sigma')^2:=\tr\Sigma+\tr\Sigma'-2\tr\Big[\big((\Sigma^\gamma)^{1/2}\Sigma'^\gamma(\Sigma^\gamma)^{1/2}\big)^{1/2}-\gamma I\Big]$. Then:
\begin{enumerate}
\item[(i)] $A-I$ is trace class, the trace in the definition of $d_\gamma$ is well defined, and $d_\gamma(\Sigma_1,\Sigma_2)^2=\tr[(A-I)S(A-I)]=\|S^{1/2}(A-I)\|_\HS^2$. In particular $\|A-I\|_\HS\le c^{-1/2}d_\gamma(\Sigma_1,\Sigma_2)$.
\item[(ii)] (Variational formula.) For every positive invertible $B$ with $B-I$ trace class, $\mathcal G(B;S,T):=\tr[(I-B)S+(I-B^{-1})T]\le d_\gamma(\Sigma_1,\Sigma_2)^2$, with equality for $B=A$.
\item[(iii)] (Two-sided first-order expansion.) With $\Phi:=\tfrac12d_\gamma(\cdot,\Sigma_2)^2$,
\[\tfrac12\tr[(I-A)(\Sigma_1'-\Sigma_1)]\le\Phi(\Sigma_1')-\Phi(\Sigma_1)\le\tfrac12\tr[(I-A')(\Sigma_1'-\Sigma_1)],\]
hence $0\le\Phi(\Sigma_1')-\Phi(\Sigma_1)-\tfrac12\tr[(I-A)(\Sigma_1'-\Sigma_1)]\le\tfrac12L_S(c,C)\|\Sigma_1'-\Sigma_1\|_\HS^2$.
\item[(iv)] $\tr[(I-A)(\Sigma_1-\Sigma_2)]\ge d_\gamma(\Sigma_1,\Sigma_2)^2$ and $d_\gamma(\Sigma_1,\Sigma_2)\le c^{-1/2}\|\Sigma_1-\Sigma_2\|_\HS$.
\item[(v)] $\|\Sigma_1-\Sigma_2\|_\HS\le d_\gamma(\Sigma_1,\Sigma_2)^2+2C^{1/2}d_\gamma(\Sigma_1,\Sigma_2)$; in particular $d_\gamma(\Sigma_1,\Sigma_2)=0$ iff $\Sigma_1=\Sigma_2$.
\end{enumerate}
\end{lemma}

\begin{proof}
(i) $T-S=\Sigma_2-\Sigma_1$ is trace class, so $A-I$ is trace class by Lemma~\ref{lem:bures}(iii). With $R=(S^{1/2}TS^{1/2})^{1/2}=S^{1/2}AS^{1/2}$ we get $R-\gamma I=S^{1/2}(A-I)S^{1/2}+\Sigma_1$, which is trace class, and $\tr(R-\gamma I)=\tr[(A-I)S]+\tr\Sigma_1$. Hence $d_\gamma^2=\tr\Sigma_2-\tr\Sigma_1-2\tr[(A-I)S]$. On the other hand $(A-I)S(A-I)=(T-S)-(A-I)S-S(A-I)$ (all terms trace class), whose trace is the same expression. The last claim follows from $S\ge cI$.

(ii) $(I-B)S$ and $(I-B^{-1})T=B^{-1}(B-I)T$ are trace class. For $B=A$: $(I-A^{-1})T=(A-I)SA$ and $\tr[(A-I)SA]=\tr[A(A-I)S]$, so $\mathcal G(A)=\tr[(I-A)S+(A-I)AS]=\tr[(A-I)^2S]=\tr[(A-I)S(A-I)]$. For general $B$, using $T=ASA$ and cyclicity, $\tr[(B^{-1}-A^{-1})T]=\tr[(AB^{-1}A-A)S]$, so
\[\mathcal G(A)-\mathcal G(B)=\tr[(B-2A+AB^{-1}A)S]=\tr\big[S^{1/2}(B-A)B^{-1}(B-A)S^{1/2}\big]\ge0.\]

(iii) $\mathcal G(B;S,T)$ is affine in $S$ and $A$ is admissible in (ii) for the pair $(S',T)$, so $d_\gamma(\Sigma_1',\Sigma_2)^2\ge \mathcal G(A;S',T)=\mathcal G(A;S,T)+\tr[(I-A)(S'-S)]=d_\gamma(\Sigma_1,\Sigma_2)^2+\tr[(I-A)(\Sigma_1'-\Sigma_1)]$. Exchanging the roles of $\Sigma_1,\Sigma_1'$ gives the upper bound. The difference of the two bounds is $\frac12\tr[(A-A')(\Sigma_1'-\Sigma_1)]\le\frac12\|A-A'\|_\HS\|\Sigma_1'-\Sigma_1\|_\HS$, and $\|A-A'\|_\HS\le L_S(c,C)\|\Sigma_1-\Sigma_1'\|_\HS$ by Lemma~\ref{lem:bures}(iii).

(iv) Apply the lower bound in (iii) with $\Sigma_1'=\Sigma_2$ (for which $\Phi(\Sigma_2)=0$ since $A(T,T)=I$): $0\ge\Phi(\Sigma_1)+\frac12\tr[(I-A)(\Sigma_2-\Sigma_1)]$. Then $d_\gamma^2\le\|A-I\|_\HS\|\Sigma_1-\Sigma_2\|_\HS\le c^{-1/2}d_\gamma\|\Sigma_1-\Sigma_2\|_\HS$ by (i).

(v) $\Sigma_2-\Sigma_1=T-S=(A-I)S(A-I)+(A-I)S+S(A-I)$, and $\|(A-I)S(A-I)\|_\HS\le\|(A-I)S^{1/2}\|_\HS^2=d_\gamma^2$, $\|(A-I)S\|_\HS\le\|(A-I)S^{1/2}\|_\HS\|S^{1/2}\|\le C^{1/2}d_\gamma$.
\end{proof}

\begin{lemma}[A sufficient condition for a bounded Bures map]\label{lem:douglas}
Let $\Sigma,\Sigma'$ be positive operators of finite trace on $\cH$ with $\Sigma'\le c^2\Sigma$ for some $c<\infty$. Then there is a bounded positive operator $A$ with $A\Sigma A=\Sigma'$ and $\|A\|\le c$.
\end{lemma}

\begin{proof}
 $\Sigma^{1/2}\Sigma'\Sigma^{1/2}\le c^2\Sigma^2$, so $R:=(\Sigma^{1/2}\Sigma'\Sigma^{1/2})^{1/2}\le c\,\Sigma$ by operator monotonicity of the square root. By Douglas' range inclusion theorem \citep[Theorem~1]{douglas1966majorization}, $R^{1/2}=\Sigma^{1/2}D$ with $\|D\|^2\le c$ and $\ker D^*\supseteq\ker\Sigma$; put $A:=DD^*$. Then $A\ge0$, $\|A\|\le c$ and $\Sigma^{1/2}A\Sigma^{1/2}=R$, hence $\Sigma^{1/2}(A\Sigma A-\Sigma')\Sigma^{1/2}=0$, so that $A\Sigma A-\Sigma'$ vanishes as a quadratic form on the closure of the range of $\Sigma$; both terms also vanish on $\ker\Sigma$, since $\ker\Sigma\subseteq\ker\Sigma'$ and $A=DD^*$ vanishes on $\ker\Sigma$. Hence $A\Sigma A=\Sigma'$.
\end{proof}

\begin{lemma}[Exact LGT with an empirical target]\label{lem:exact}
Assume $(\Phi)$, and let $\Pbb_1=\frac1n\sum_{j=1}^n\delta_{y_j}$ with $n\ge2$ distinct points. Write $\mathcal Y:=\operatorname{ran}\Sigma_1=\operatorname{span}\{\varphi(y_j)-m_1\}$, $\Pi_1$ for the orthogonal projection onto $\mathcal Y$, $\Pi_1^\perp:=I-\Pi_1$, $\lambda_\star>0$ for the smallest positive eigenvalue of $\Sigma_1$ and, for a law $P$ on $\Rbb^d$, $S_P:=\Pi_1\Sigma_P\Pi_1$, viewed as an operator on $\mathcal Y$.
\begin{enumerate}
\item[(i)] $F_0(P)=\int V\,dP+\frac12\|\Pi_1(m_P-m_1)\|^2+\frac12d_0(S_P,\Sigma_1)^2$, where $V(x):=\frac12\|\Pi_1^\perp(\varphi(x)-m_1)\|^2$ is half the squared distance from $\varphi(x)$ to the affine span of the features of the training points, and $d_0$ is computed on $\mathcal Y$.
\item[(ii)] If $S_P$ is positive definite, let $\tilde A_P$ be the Bures map from $S_P$ to $\Sigma_1$ on $\mathcal Y$. Then $A_P:=\Pi_1\tilde A_P\Pi_1$ is a bounded positive operator with $A_P\Sigma_PA_P=\Sigma_1$.
\item[(iii)] $\lambda_{\min}(S_P)^{1/2}\ge\lambda_\star^{1/2}-(2F_0(P))^{1/2}$, and if $S_P\ge sI$ with $s>0$, then $\|A_P\|\le\kappa_0s^{-1/2}$.
\item[(iv)] If $k$ is the Gaussian kernel and $P$ has a density, then $\dim\mathcal Y=n-1$ and $S_P$ is positive definite.
\end{enumerate}
\end{lemma}

\begin{proof}

(i) Let $X:=\Sigma_1^{1/2}\Sigma_P^{1/2}$. The operators $X^*X=\Sigma_P^{1/2}\Sigma_1\Sigma_P^{1/2}$ and $XX^*=\Sigma_1^{1/2}\Sigma_P\Sigma_1^{1/2}$ have the same non-zero eigenvalues, with multiplicities, so their square roots have the same trace. Since $\Sigma_1^{1/2}=\Pi_1\Sigma_1^{1/2}\Pi_1$, the second operator vanishes on $\mathcal Y^\perp$ and equals $\Sigma_1^{1/2}S_P\Sigma_1^{1/2}$ on $\mathcal Y$, whose square root has, by the same argument on $\mathcal Y$, the same trace as $(S_P^{1/2}\Sigma_1S_P^{1/2})^{1/2}$. With $\tr\Sigma_P=\tr S_P+\tr(\Pi_1^\perp\Sigma_P\Pi_1^\perp)$, this gives $d_0(\Sigma_P,\Sigma_1)^2=\tr(\Pi_1^\perp\Sigma_P\Pi_1^\perp)+d_0(S_P,\Sigma_1)^2$. Finally, $\|m_P-m_1\|^2=\|\Pi_1(m_P-m_1)\|^2+\|\Pi_1^\perp(m_P-m_1)\|^2$, and $\|\Pi_1^\perp(m_P-m_1)\|^2+\tr(\Pi_1^\perp\Sigma_P\Pi_1^\perp)=\int\|\Pi_1^\perp(\varphi(x)-m_1)\|^2\,dP(x)=2\int V\,dP$. Since the affine span of the $\varphi(y_j)$ is $m_1+\mathcal Y$, $2V(x)$ is the squared distance from $\varphi(x)$ to it.

(ii) On the finite-dimensional space $\mathcal Y$, with $S:=S_P$ positive definite, $\tilde A_P:=S^{-1/2}(S^{1/2}\Sigma_1S^{1/2})^{1/2}S^{-1/2}$ is positive and satisfies $\tilde A_PS\tilde A_P=\Sigma_1$. Hence $A_P\Sigma_PA_P=\Pi_1\tilde A_PS_P\tilde A_P\Pi_1=\Sigma_1$.

(iii) Let first $S:=S_P$ be positive definite and $\tilde A:=\tilde A_P$. Then $\tr[(\tilde A-I)S(\tilde A-I)]=\tr\Sigma_1+\tr S-2\tr(S^{1/2}\tilde AS^{1/2})=d_0(S,\Sigma_1)^2$, since $S^{1/2}\tilde AS^{1/2}=(S^{1/2}\Sigma_1S^{1/2})^{1/2}$. For a unit vector $v\in\mathcal Y$, therefore, $\lambda_\star^{1/2}\le\langle v,\Sigma_1v\rangle^{1/2}=\|S^{1/2}\tilde Av\|\le\|S^{1/2}v\|+\|S^{1/2}(\tilde A-I)\|_\HS=\|S^{1/2}v\|+d_0(S,\Sigma_1)$, and taking for $v$ an eigenvector of $S$ for its smallest eigenvalue gives $\lambda_{\min}(S)^{1/2}\ge\lambda_\star^{1/2}-d_0(S,\Sigma_1)$. If $S$ is singular, apply this to $S+\epsilon I$ and let $\epsilon\to0$. Conclude with $d_0(S_P,\Sigma_1)^2\le2F_0(P)$, by (i). Finally, if $S\ge sI$, then $\|S^{1/2}\tilde A\|^2=\|\tilde AS\tilde A\|=\|\Sigma_1\|\le\tr\Sigma_1\le\kappa_0^2$, so $\|A_P\|=\|\tilde A\|\le s^{-1/2}\|S^{1/2}\tilde A\|\le\kappa_0s^{-1/2}$.

(iv) Every $v\in\mathcal Y$ is of the form $v=\sum_ja_j\varphi(y_j)$ with $\sum_ja_j=0$, and since the Gaussian kernel is strictly positive definite, $\|v\|^2=a^\top Ka>0$ unless $a=0$, where $K:=(k(y_i,y_j))_{ij}$; in particular $\dim\mathcal Y=n-1$. For $v\ne0$, $\langle v,S_Pv\rangle=\langle v,\Sigma_Pv\rangle$ is the variance under $P$ of $f:=\langle v,\varphi(\cdot)\rangle=\sum_ja_jk(y_j,\cdot)$, which is non-zero (as $\|v\|^2=\sum_ja_jf(y_j)$), real-analytic, and vanishes at infinity. If this variance were zero, $f$ would equal a constant $c$ on a set of positive Lebesgue measure, hence everywhere by analyticity, and $c=0$ since $f$ vanishes at infinity, a contradiction. As $\mathcal Y$ is finite-dimensional, $S_P$ is positive definite.
\end{proof}

\begin{lemma}[Derivatives of the canonical feature map]\label{lem:deriv-reproducing}
Let $k$ be a kernel on $\Rbb^d$ with RKHS $\cH$ and canonical feature map $\varphi(x)=k(x,\cdot)$, and let $m\ge1$. Assume that the mixed partial derivatives $\partial_x^\alpha\partial_y^\alpha k$ exist and are continuous on $\Rbb^d\times\Rbb^d$ for every multi-index $\alpha$ with $|\alpha|\le m$. Then $\varphi$ is $m$ times continuously Fr\'echet differentiable, with partial derivatives $\partial^\alpha\varphi(x)=\partial_x^\alpha k(x,\cdot)\in\cH$, and for $|\alpha|,|\beta|\le m$, $x,y\in\Rbb^d$ and $f\in\cH$,
\[\langle\partial^\alpha\varphi(x),\partial^\beta\varphi(y)\rangle=\partial_x^\alpha\partial_y^\beta k(x,y),\qquad\langle\partial^\alpha\varphi(x),f\rangle=\partial^\alpha f(x).\]
In particular, $G_{ij}(x)=\partial_{x_i}\partial_{y_j}k(x,y)|_{y=x}$. For the Gaussian kernel, all these derivatives exist and are bounded, so that the regularity part of $(\Phi)$ holds with $\kappa_0=1$, and $G=\sigma^{-2}I$.
\end{lemma}

\begin{proof}
For $|\alpha|=1$, the existence and continuity of $\partial^\alpha\varphi$, and the first identity for $\beta=\alpha$, are \citet[Lemma~4.34]{steinwart2008support}. For higher orders, note that $x\mapsto\partial^\alpha\varphi(x)$ is a feature map of the kernel $\partial_x^\alpha\partial_y^\alpha k$, and apply the same lemma to it, by induction on $|\alpha|$. A map from an open subset of $\Rbb^d$ into a Banach space with continuous partial derivatives up to order $m$ is $m$ times continuously Fr\'echet differentiable. The general identities follow by differentiating $k(x,y)=\langle\varphi(x),\varphi(y)\rangle$ and $f(x)=\langle\varphi(x),f\rangle$; see also \citet{zhou2008derivative}. For the Gaussian kernel, $\partial_x^\alpha\partial_y^\beta k$ is bounded for all $\alpha,\beta$, $k(x,x)=1$, and $G=-\nabla^2\kappa(0)=\sigma^{-2}I$ for $\kappa(z)=e^{-\|z\|^2/(2\sigma^2)}$.
\end{proof}

\begin{lemma}[Forward matching is a projection]\label{lem:projection}
Let $x\in\Rbb^d$ and $v\in\cH$, write $D:=D\varphi(x)$ and $G:=D^*D$, and assume that $G$ is invertible.
\begin{enumerate}
\item[(i)] The function $u\mapsto\|Du-v\|^2$ on $\Rbb^d$ has the unique minimiser $u^\star=G^{-1}D^*v$, and $Du^\star=\Pi_xv$, where $\Pi_x:=DG^{-1}D^*$ is the orthogonal projection of $\cH$ onto the tangent space $\mathrm T_x$.
\item[(ii)] $\|v\|^2=\|\Pi_xv\|^2+\|v-\Pi_xv\|^2$, and $\langle u^\star,Gu^\star\rangle=\|\Pi_xv\|^2$.
\item[(iii)] If $M$ is a symmetric matrix with $M\ge G$, then $u_M:=M^{-1}D^*v$ satisfies $\langle u_M,Mu_M\rangle\le\|\Pi_xv\|^2$.
\end{enumerate}
\end{lemma}

\begin{proof}
(i) The function $u\mapsto\|Du-v\|^2$ is a convex quadratic on $\Rbb^d$ with gradient $2(Gu-D^*v)$; since $G$ is invertible, its unique minimiser solves $Gu=D^*v$, that is, $u^\star=G^{-1}D^*v$. The operator $\Pi_x=DG^{-1}D^*$ is self-adjoint, satisfies $\Pi_x^2=DG^{-1}(D^*D)G^{-1}D^*=\Pi_x$ and $\Pi_xD=D$, and its range is contained in $\operatorname{ran}D$; it is therefore the orthogonal projection onto $\operatorname{ran}D=\mathrm T_x$, and $Du^\star=\Pi_xv$. (ii) The first identity is Pythagoras' theorem for the orthogonal decomposition $v=\Pi_xv+(v-\Pi_xv)$. Moreover $\langle u^\star,Gu^\star\rangle=\langle G^{-1}D^*v,D^*v\rangle=\langle v,\Pi_xv\rangle=\|\Pi_xv\|^2$. (iii) If $M\ge G>0$, then $M^{-1}\le G^{-1}$, so that $\langle u_M,Mu_M\rangle=\langle D^*v,M^{-1}D^*v\rangle\le\langle D^*v,G^{-1}D^*v\rangle=\|\Pi_xv\|^2$ by (ii).
\end{proof}

\begin{lemma}[The regularised transport]\label{lem:ridge}
Assume $(\Phi)$ and $\gamma>0$, and let $P$ be a law on $\Rbb^d$.
\begin{enumerate}
\item[(i)] The Bures map $A_{P, \gamma}$ between the regularised lifts exists and is unique, $a_\gamma^{-1}I\le A_{P, \gamma}\le a_\gamma I$ with $a_\gamma:=(1+\kappa_0^2/\gamma)^{1/2}$, and the operator $A_{P, \gamma}-I$ is trace-class.
\item[(ii)] If $k$ is characteristic, $F_\gamma(P)=0$ if and only if $P=\Pbb_1$.
\end{enumerate}
\end{lemma}

\begin{proof}[Proof of Lemma~\ref{lem:ridge}]
(i) Write $S:=\Sigma_P^\gamma$ and $T:=\Sigma_1^\gamma$. Since $\|\Sigma_P\|\le\tr\Sigma_P\le\kappa_0^2$, and likewise for $\Sigma_1$, both $S$ and $T$ belong to $\mathcal S(\gamma,\Lambda_\gamma)$ with $\Lambda_\gamma:=\kappa_0^2+\gamma$. Lemma~\ref{lem:bures}(i)--(ii) gives the existence and uniqueness of $A_{P,\gamma}$ and the bounds $a_\gamma^{-1}I\le A_{P,\gamma}\le a_\gamma I$, with $a_\gamma=(\Lambda_\gamma/\gamma)^{1/2}$. Since $T-S=\Sigma_1-\Sigma_P$ is of finite trace, Lemma~\ref{lem:bures}(iii) gives $\|A_{P,\gamma}-I\|_1\le L_T(\gamma,\Lambda_\gamma)\|\Sigma_1-\Sigma_P\|_1<\infty$, and Lemma~\ref{lem:functional}(i) gives $d_\gamma(\Sigma_P,\Sigma_1)^2=\|S^{1/2}(A_{P,\gamma}-I)\|_\HS^2$. (ii) By Lemma~\ref{lem:functional}(v), $d_\gamma(\Sigma_P,\Sigma_1)=0$ if and only if $\Sigma_P=\Sigma_1$, so $F_\gamma(P)=0$ if and only if $m_P=m_1$ and $\Sigma_P=\Sigma_1$. If $k$ is characteristic, $m_P=m_1$ already implies $P=\Pbb_1$, and conversely $P=\Pbb_1$ gives equal moments.
\end{proof}

\subsection{Proofs of the propositions}

\begin{proof}[Proof of Proposition~\ref{prop:lift}]
(i) is Lemma~\ref{lem:lift}(i). (ii) Since $F_0(P)\ge\frac12\|m_P-m_1\|^2$, $F_0(P)=0$ implies $m_P=m_1$, hence $P=\Pbb_1$ when $k$ is characteristic; conversely, $P=\Pbb_1$ gives equal moments. (iii) Without loss of generality, $\Pbb_1$ charges $n\ge2$ distinct points, since otherwise $\Sigma_1=0$ has no positive eigenvalue. Write $\lambda_\star:=\lambda_{\min}^+(\Sigma_1)>0$, as in Lemma~\ref{lem:exact}, and $w:=W_2(\cN_P,\cN_{\Pbb_1})=(2F_0(P))^{1/2}<\lambda_\star^{1/2}$. By Lemma~\ref{lem:exact}(iii), $S_P\ge sI$ with $s:=(\lambda_\star^{1/2}-w)^2>0$, so by Lemma~\ref{lem:exact}(ii)--(iii) the Bures map $A_P$ exists as a bounded positive operator, with $\|A_P\|\le\kappa_0s^{-1/2}=\kappa_0/(\lambda_\star^{1/2}-w)$. The affine map $T_P$ is then optimal (Section~\ref{sec:bg-ot}), the measures $((1-t)\id+tT_P)_\#\cN_P$, $t\in[0,1]$, form the geodesic from $\cN_P$ to $\cN_{\Pbb_1}$, and $v_P=T_P-\id$ is well defined.
\end{proof}

\begin{proof}[Proof of Proposition~\ref{prop:pullback}]
Apply Lemma~\ref{lem:projection}(i) with $v=v_P(\varphi(x))$.
\end{proof}

\begin{proof}[Proof of Proposition~\ref{prop:firstvar}]
(i) Since $\int(\varphi-m_P)\,dP=0$, $\int\|v_P(\varphi)\|^2dP=\|m_1-m_P\|^2+\int\|(A_{P,\gamma}-I)(\varphi-m_P)\|^2dP$, and the last integral is $\tr[(A_{P,\gamma}-I)\Sigma_P(A_{P,\gamma}-I)]=\tr[(A_{P,\gamma}-I)S(A_{P,\gamma}-I)]-\gamma\|A_{P,\gamma}-I\|_\HS^2$ with $S=\Sigma_P+\gamma I$; conclude with Lemma~\ref{lem:functional}(i).

(ii)
We first derive an expansion that holds for any two random variables $X\sim P$ and $X'\sim P'$ on a common probability space. Write $m=m_P$, $m'=m_{P'}$, $\Sigma=\Sigma_P$, $\Sigma'=\Sigma_{P'}$, $A=A_{P,\gamma}$, $\xi=\varphi(X)-m$ and $\delta=\varphi(X')-\varphi(X)$. Then $m'-m=\mathbb E\delta$ and $\Sigma'-\Sigma=\mathbb E[\xi\otimes(\delta-\mathbb E\delta)+(\delta-\mathbb E\delta)\otimes\xi]+\operatorname{Cov}(\delta)$, where $\operatorname{Cov}(\delta)=\mathbb E[(\delta-\mathbb E\delta)\otimes(\delta-\mathbb E\delta)]$. By Lemma~\ref{lem:functional}(iii), with $c=\gamma$ and $C=\Lambda_\gamma:=\kappa_0^2+\gamma$,
\begin{gather*}\tfrac12d_\gamma(\Sigma',\Sigma_1)^2-\tfrac12d_\gamma(\Sigma,\Sigma_1)^2=\tfrac12\tr[(I-A)(\Sigma'-\Sigma)]+\rho,\\0\le\rho\le\tfrac12L_S(\gamma,\Lambda_\gamma)\|\Sigma'-\Sigma\|_\HS^2.\end{gather*}
Also $\frac12\|m'-m_1\|^2-\frac12\|m-m_1\|^2=\langle m-m_1,\mathbb E\delta\rangle+\frac12\|\mathbb E\delta\|^2$, and, since $\mathbb E\xi=0$, $\frac12\tr[(I-A)(\Sigma'-\Sigma)]=\mathbb E\langle(I-A)\xi,\delta\rangle+\frac12\tr[(I-A)\operatorname{Cov}(\delta)]$. Adding, and using $v_P(\varphi(X))=(m_1-m)+(A-I)\xi$,
\begin{equation}\label{eq:expansion}
F_\gamma(P')-F_\gamma(P)=-\mathbb E\big\langle v_P(\varphi(X)),\delta\big\rangle+\tfrac12\|\mathbb E\delta\|^2+\tfrac12\tr\big[(I-A)\operatorname{Cov}(\delta)\big]+\rho.
\end{equation}
We bound the last three terms by a multiple of $\mathbb E|X'-X|^2$. Since $\|\mathbb E\delta\|^2+\tr\operatorname{Cov}(\delta)=\mathbb E\|\delta\|^2\le\kappa_1^2\mathbb E|X'-X|^2$ and $-(a_\gamma-1)I\le I-A\le I$ by Lemma~\ref{lem:ridge}(i), the second and third terms are at most $\frac12a_\gamma\kappa_1^2\mathbb E|X'-X|^2$ in absolute value; and $\|\Sigma'-\Sigma\|_\HS\le4\kappa_0\kappa_1\mathbb E|X'-X|$ by Lemma~\ref{lem:lift}(ii), so that $\rho\le8\kappa_0^2\kappa_1^2L_S(\gamma,\Lambda_\gamma)\mathbb E|X'-X|^2$. In the first term, $\|\delta-D\varphi(X)(X'-X)\|\le\frac12\kappa_2|X'-X|^2$, and $\|v_P(\varphi(x))\|\le\|m_1-m\|+\|A-I\|\,\|\varphi(x)-m\|\le2\kappa_0a_\gamma$ by Lemma~\ref{lem:lift}(i) and $\|A-I\|\le a_\gamma-1$. Hence
\begin{equation}\label{eq:expansion2}
\Big|F_\gamma(P')-F_\gamma(P)+\mathbb E\big\langle D\varphi(X)^*v_P(\varphi(X)),X'-X\big\rangle\Big|\le K\,\mathbb E|X'-X|^2
\end{equation}
for a constant $K$ that depends only on $\kappa_0,\kappa_1,\kappa_2$ and $\gamma$. Taking $X'=X+tu(X)$ and letting $t\to0$ gives (ii).

(iii)
  Fix $\tau\ge0$ and $s$ with $\tau+s\ge0$, let $X_0\sim\Pbb_0$, and apply~\eqref{eq:expansion2} to $X=\Phi_\tau(X_0)$ and $X'=\Phi_{\tau+s}(X_0)$. For every law $P$ and every $x$, $|b_P(x)|\le\|G(x)^{-1}\|\kappa_1\|v_P(\varphi(x))\|\le2\vartheta\kappa_0\kappa_1a_\gamma=:B$, so that $|X'-X|\le B|s|$; and, if $\ell$ is the Lipschitz constant of $r\mapsto b_{P_r}(\Phi_r(x))$,
\[\big|X'-X-s\,b_{P_\tau}(X)\big|=\Big|\int_\tau^{\tau+s}\big[b_{P_r}(\Phi_r(X_0))-b_{P_\tau}(\Phi_\tau(X_0))\big]\,dr\Big|\le\tfrac12\ell s^2.\]
Since $\|D\varphi(X)^*v_{P_\tau}(\varphi(X))\|\le2\kappa_0\kappa_1a_\gamma$, it follows that\[F_\gamma(P_{\tau+s})-F_\gamma(P_\tau)=-s\,\mathbb E\langle D\varphi(X)^*v_{P_\tau}(\varphi(X)),b_{P_\tau}(X)\rangle+O(s^2),\]and $\mathbb E\langle D\varphi(X)^*v_{P_\tau}(\varphi(X)),b_{P_\tau}(X)\rangle=\int\|b_{P_\tau}\|_G^2\,dP_\tau$ because $b_{P_\tau}=G^{-1}D\varphi^*v_{P_\tau}(\varphi)$. This proves the differentiability and the first equality. By the definition of $\bar\eta$ and Proposition~\ref{prop:firstvar}(i), $\int\|b_P\|_G^2dP=\bar\eta(P)\int\|v_P(\varphi)\|^2dP=\bar\eta(P)\big(2F_\gamma(P)-\gamma\|A_{P,\gamma}-I\|_\HS^2\big)=2\bar\eta(P)\varepsilon(P)F_\gamma(P)$, which is the second equality; and $\varepsilon(P)\in[0,1]$ because both $\int\|v_P(\varphi)\|^2dP$ and $\gamma\|A_{P,\gamma}-I\|_\HS^2$ are nonnegative.
\end{proof}

\begin{proof}[Proof of Proposition~\ref{prop:representer}]
 With $W:=K_{LL}^{-1/2}$, the vectors $e_i:=\sum_lW_{il}\varphi(\ell_l)$, $i\le m$, form an orthonormal basis of $V$, since $\langle e_i,e_j\rangle=(WK_{LL}W)_{ij}=\delta_{ij}$, and $\langle e_i,\varphi(z)\rangle=(Wk_L(z))_i$, so that $\varphi_L(z)$ are the coordinates of $\Pi_V\varphi(z)$. (i) The lifted means are averages of features of the $\ell_l$, and the lifted covariances are averages of $(\varphi(x)-m)\otimes(\varphi(x)-m)$ with $\varphi(x)-m\in V$; this gives the first claims. With respect to $\cH=V\oplus V^\perp$, $\Sigma_P^\gamma$ and $\Sigma_1^\gamma$ are block diagonal, with block $\gamma I$ on $V^\perp$. If $\tilde A$ is the Bures map between the blocks on $V$, then $A:=\tilde A\oplus I$ satisfies $A\Sigma_P^\gamma A=\Sigma_1^\gamma$; for $\gamma>0$, the positive solution is unique, and is this one. The trace in $d_\gamma$ splits accordingly, and the block on $V^\perp$ contributes $\tr[(\gamma^2I)^{1/2}-\gamma I]=0$. (ii) Since $A_{P,\gamma}-I$ vanishes on $V^\perp$, $(A_{P,\gamma}-I)(\varphi(z)-m_P)=(A_{P,\gamma}-I)\Pi_V(\varphi(z)-m_P)\in V$, whence $v_P(\varphi(z))\in V$, with coordinates $\mathbf v_P(z)$. Writing $v_P(\varphi(z))=\sum_i\mathbf v_{P,i}(z)e_i=\sum_l(W\mathbf v_P(z))_l\varphi(\ell_l)$, and using $D\varphi(z)^*\varphi(\ell)=\nabla_zk(z,\ell)$, which follows by differentiating $k(z,\ell)=\langle\varphi(z),\varphi(\ell)\rangle$, Proposition~\ref{prop:pullback} gives $b_P(z)=G(z)^{-1}\sum_l(W\mathbf v_P(z))_l\nabla_zk(z,\ell_l)$, and $W\mathbf v_P(z)=W\big[(m_1-m_P)-(A_{P,\gamma}-I)m_P\big]+W(A_{P,\gamma}-I)Wk_L(z)=a_0+Ck_L(z)$. Finally, $\|v_P(\varphi(z))\|=|\mathbf v_P(z)|$, since the coordinates are orthonormal.
\end{proof}

\section{Implementation and experimental details}\label{app:impl}\label{app:exp}

\paragraph{Data, protocol and metrics.} The digit-3 data are 9{,}000 training, 1{,}000 validation and 2{,}000 test images of the digit 3 from QMNIST; for ten digits, the QMNIST training and test files are pooled, shuffled with a fixed seed and split into 20{,}000, 2{,}000 and 2{,}000 images. The codes are those of convolutional autoencoders trained by reconstruction only, with codes of dimension $16$ for digit 3 and $32$ for ten digits. After every LGT step, and after every 2{,}000 training steps of a network, 2{,}000 probe samples from fixed source noise are scored against the validation images by FD. For a sample, let $d_1\le d_2$ be the distances to its two nearest training images. A checkpoint is \emph{eligible} if its \emph{nn-ratio}, the median of $d_1$ over the samples divided by the same median for held-out images, is at least $0.95$, and if at most $10\%$ of its samples are close copies, with $d_1$ below the $5\%$ quantile of the held-out values; on codes, these statistics are computed after decoding. The rule binds for several configurations of LGT, but not for the U-Nets (validation nn-ratios of at least $0.96$ and at most $5.3\%$ close copies). The best eligible checkpoint over all configurations and steps is scored once on the test set, with 2{,}000 samples from new noise. Memorised samples have $d_1<d_2/3$ \citep{yoon2023diffusion,gu2025memorization}, and precision and recall use $k=5$ in LeNet features. Table~\ref{tab:full} also reports the energy distance \citep{szekely2013energy} in pixel space, on which we base no claim.

\begin{table}[ht]
\centering
\small
\begin{adjustbox}{max width=\linewidth}\begin{tabular}{lcccccrr}
\toprule
 & FD & Precision & Recall & Close copies & ED $\times10^3$ & Fit (s) & Per config.\ (s) \\
\midrule
\multicolumn{8}{l}{\textbf{Digit 3}} \\
Real training images & $1.8$ & $0.944$ & $0.937$ & -- & $-1.5$ & & \\
\addlinespace[2pt]
\multicolumn{8}{l}{\emph{Pixel space}} \\
\quad LGT (pixel), whole images & $59.3\pm2.4$ & $0.975$ & $0.788$ & $9.7\%$ & $11.6$ & $2.2$ & $3.9$ \\
\quad LGT (pixel), patches $7\times7$ & $4.1\pm0.6$ & $0.941$ & $0.925$ & $9.4\%$ & $3.4$ & $8.9$ & $13$ \\
\quad LGT (pixel), patches $5\times5$ & $3.5\pm0.7$ & $0.917$ & $0.943$ & $5.5\%$ & $2.9$ & $35.9$ & $56$ \\
\quad U-Net, flow matching & $4.4\pm0.7$ & $0.959$ & $0.919$ & $3.6\%$ & $12.9$ & $1{,}733$ & $2{,}196$ \\
\quad U-Net, diffusion & $2.7\pm0.5$ & $0.942$ & $0.935$ & $3.8\%$ & $1.7$ & $484$ & $1{,}279$ \\
\addlinespace[2pt]
\multicolumn{8}{l}{\emph{Autoencoder codes}} \\
\quad LGT (latent) & $3.2\pm0.5$ & $0.965$ & $0.913$ & $10.5\%$ & $6.6$ & $13$ & $18$ \\
\quad Gaussian mixture & $3.1\pm0.4$ & $0.969$ & $0.903$ & $12.1\%$ & $7.5$ & $29$ & $21$ \\
\quad Flow matching, MLP & $3.0\pm0.2$ & $0.964$ & $0.914$ & $10.7\%$ & $7.5$ & $92$ & $120$ \\
\quad VAE & $7.9\pm1.5$ & $0.968$ & $0.872$ & $6.3\%$ & $35.5$ & $85$ & $62$ \\
\midrule
\multicolumn{8}{l}{\textbf{Ten digits}} \\
Real training images & $5.6$ & $0.954$ & $0.948$ & -- & $1.9$ & & \\
\addlinespace[2pt]
\multicolumn{8}{l}{\emph{Pixel space}} \\
\quad LGT (pixel), whole images & $89.9\pm5.2$ & $0.953$ & $0.808$ & $4.2\%$ & $2.1$ & $5.1$ & $4.4$ \\
\quad LGT (pixel), patches $7\times7$ & $10.5\pm1.2$ & $0.861$ & $0.970$ & $8.2\%$ & $3.0$ & $74$ & $66$ \\
\quad LGT (pixel), coarse to fine & $8.5\pm0.5$ & $0.891$ & $0.968$ & $8.6\%$ & $3.6$ & $38$ & $53$ \\
\quad U-Net, flow matching & $6.0\pm0.1$ & $0.929$ & $0.956$ & $3.7\%$ & $2.6$ & $4{,}674$ & $3{,}308$ \\
\quad U-Net, diffusion & $6.1\pm0.5$ & $0.924$ & $0.965$ & $4.6\%$ & $0.8$ & $2{,}183$ & $2{,}702$ \\
\addlinespace[2pt]
\multicolumn{8}{l}{\emph{Autoencoder codes}} \\
\quad LGT (latent) & $6.5\pm1.0$ & $0.932$ & $0.958$ & $6.9\%$ & $4.3$ & $25$ & $27$ \\
\quad Gaussian mixture & $8.9\pm1.7$ & $0.964$ & $0.927$ & $7.1\%$ & $5.0$ & $45$ & $31$ \\
\quad Flow matching, MLP & $6.2\pm0.7$ & $0.955$ & $0.945$ & $6.7\%$ & $6.7$ & $217$ & $326$ \\
\quad VAE & $83.2\pm0.4$ & $0.903$ & $0.901$ & $2.8\%$ & $54.7$ & $222$ & $196$ \\
\bottomrule
\end{tabular}\end{adjustbox}
\caption{Every configuration of Section~\ref{sec:experiments}, scored on the test set as in Table~\ref{tab:main}. ED: energy distance in pixel space, an unbiased estimate (hence negative for the real training images of digit 3), times $10^3$.
}
\label{tab:full}
\end{table}

\paragraph{Implementation of LGT.} For a Gaussian kernel the Nystr\"om features are $\varphi_L(x)=Wk_L(x)$ with $W=K_{LL}^{-1/2}$, computed by a symmetric eigendecomposition of $K_{LL}$ in which null directions are discarded, with landmarks drawn without replacement from the training sample before every step. At every step the lifted means and covariances of the cloud and of the training sample are computed in these coordinates, $\gamma=10^{-6}$ is added to both covariances, the Bures map is obtained from the eigendecomposition of $T^{1/2}ST^{1/2}$, with $S$ and $T$ the regularised covariances of the cloud and of the training sample, and the velocity is evaluated with~\eqref{eq:mixture}. With Nystr\"om features, the particles are moved with the metric $\sigma^{-2}I$ of the full Gaussian kernel, rather than with the metric $G_L(x)=D\varphi(x)^*\Pi_LD\varphi(x)$ of $\varphi_L$, which vanishes away from the landmarks; the velocity is then $\sigma^2D\varphi_L(x)^*v_P(\varphi_L(x))$, a multiple of the Euclidean gradient. The step size is chosen by Armijo backtracking: the trial step $\min\{2\tau_{k-1},\tau_{\max},\ell/\max_i|b(x_i)|\}$, with $\tau_{k-1}$ the previous step (reset to $1/2$ at the start of each stage), $\tau_{\max}=8$ and $\ell=\sigma$, is halved, at most thirty times, until $F(P_{k+1})\le F(P_k)-c\,\tau\,g\,\frac1N\sum_i|b(x_i)|^2$, with $c=10^{-4}$, $F$ the objective $F_\gamma$ in these coordinates and $g=\sigma^{-2}$. With $R>1$ landmark sets per step, the velocities of the $R$ sets are averaged, and the line search uses the average of their objectives and of their rates of decrease. Unless stated otherwise, LGT uses $J=8$ stages and $m=1{,}000$ landmarks, fitted on a cloud of $N=n$ draws.

\paragraph{Kernels and schedules.} The $J$ bandwidths are geometrically spaced, from the median distance between training points to $f$ times the median distance from a training point to its nearest neighbour, both estimated on subsamples of the training set; $f$ and the number of steps per stage are tuned for every kernel. With the Gaussian kernel on whole images, $f\in\{1.25,1,0.8,0.6,0.4\}$ and there are $6$ or $10$ steps per stage; the landmarks are one set of $1{,}000$ on digit 3 and two sets of $500$ on ten digits. Patch kernels use patches of $s\times s$ pixels placed with stride $t$, the last patch of each row and column flush with the border, with $(s,t)$ equal to $(14,7)$, $(10,6)$, $(7,3)$ or $(5,2)$, giving $9$, $16$, $64$ and $169$ patches; their bandwidths are computed from the distances between patches at the same position that are not identically zero. With $c_j$ the number of patches that contain pixel $j$, their metric is the constant diagonal matrix $G=(g/Q)\,\mathrm{diag}(c_1,\dots,c_d)$, and the displacement cap uses $\ell=(g\,\bar c/Q)^{-1/2}$, with $\bar c$ the mean of the $c_j$. The coarse-to-fine schedule uses the whole image in stage 1, patches of $14\times14$ pixels in stages 2--3 and $10\times10$ in stage 4, then $7\times7$, each stage with a bandwidth at the same relative position as in the schedule of its patch size alone. On digit 3, patch kernels use the values of $f$ and steps per stage of whole images, widened for $5\times5$ patches to $f$ from $0.2$ to $1.25$, $4$ to $24$ steps per stage and $500$ to $2{,}000$ landmarks; on ten digits, $f\in\{1.25,1.6,2\}$, with $10$ or $16$ steps per stage and $1{,}000$ or $2{,}000$ landmarks, and also $f\in\{0.8,1\}$, $6$ steps per stage and $3{,}000$ landmarks for the coarse-to-fine schedule. On codes, LGT uses the Gaussian kernel, with $f$ from $0.2$ (digit 3) or $0.4$ (ten digits) to $1.25$, $6$ to $24$ steps per stage, $100$ (digit 3) or $250$ (ten digits) to $2{,}000$ landmarks, and a ridge (below) of $0$ or $10^{-3}\tr\Sigma_1$, and also $10^{-2}\tr\Sigma_1$ on digit 3.

\paragraph{Ridge and entropy.}\label{app:ridge} The entropic objective replaces the Bures term by the Sinkhorn divergence between the lifts \citep{feydy2019interpolating}, with entropic penalty $\epsilon\tr(\Sigma_1+\gamma I)$; the ridge adds $(\epsilon/2)\tr\Sigma_1$ to both lifted covariances, the strength matched to $\epsilon$ as in Section~\ref{sec:ridge}. We compared the two over five seeds at $\epsilon\in\{10^{-4},3\cdot10^{-4}\}$, and they behave alike. On digit 3 with whole images, both improve the test FD, from $59.3$ to $55.7$ and $51.3$ with the ridge and to $55.6$ and $53.8$ with the entropic objective; with $7\times7$ patches ($4.08$ without regularisation) they give $4.2$ to $4.6$, and on the codes of ten digits ($6.52$) $6.5$ to $6.9$, changes smaller than the standard deviation across seeds. Larger strengths, up to $\epsilon=10^{-1}$, eventually worsen all three settings.

\paragraph{Flow matching and diffusion.} Flow matching uses independent couplings and straight paths \citep{lipman2023flow,tong2024improving}. The networks are trained with Adam, an exponential moving average of the weights with decay $0.999$ and an evaluation every 2{,}000 steps, with a midpoint solver of 32 steps for flow matching; each configuration is trained for at most 300{,}000 steps, and until 25 evaluations (20 for the MLP below) after the first 20{,}000 steps bring no improvement. In pixel space, the network is a U-Net with $c$, $2c$ and $2c$ channels at its three resolutions, tuned over $c\in\{32,64,128\}$ and learning rates in $\{1,2,5\}\cdot10^{-4}$; trained by flow matching, it is sampled with 128 midpoint steps. The diffusion model uses a linear schedule of $T=1{,}000$ noise levels, from $\beta_1=10^{-4}$ to $\beta_T=0.02$, and predicts the noise; it shares the network, the optimiser, the moving average and the evaluations of flow matching, and is selected and sampled with 50 deterministic DDIM steps. On codes, flow matching trains a multilayer perceptron (MLP) with four layers of equal width, a time embedding of dimension $64$ and batches of $128$, tuned over widths $\{512,1024,2048\}$ and learning rates $\{0.5,1,2,5\}\cdot10^{-4}$; four of its configurations did not run on one seed of ten digits. Several selections lie at an edge of these grids, so that larger grids might improve the networks: the width of the U-Nets on every seed and, for the MLP, the largest width on every seed of ten digits and the smallest learning rate on four of the five seeds of digit 3.

\paragraph{VAE and Gaussian mixture.} The VAE has the architecture of the autoencoders of the codes, a Bernoulli likelihood and a weight $\beta$ on the Kullback--Leibler term, and its samples are the means of the decoder at codes drawn from $\cN(0,I)$. It is trained with Adam (learning rate $10^{-3}$, batches of 128) for at most 3{,}000 epochs, until 20 evaluations, one every 5 epochs, bring no improvement, and tuned over codes of dimension $16$ or $32$ and $\beta\in\{0.25,0.5,1\}$, and also $\beta\in\{2,4\}$ on ten digits. The Gaussian mixture is fitted to the codes, with full covariances and $K\in\{1,2,5,10,20,50,100,200,500\}$ components.

\bibliographystyle{plainnat}
\bibliography{refs}

\begin{thebibliography}{83}
\providecommand{\natexlab}[1]{#1}
\providecommand{\url}[1]{\texttt{#1}}
\expandafter\ifx\csname urlstyle\endcsname\relax
  \providecommand{\doi}[1]{doi: #1}\else
  \providecommand{\doi}{doi: \begingroup \urlstyle{rm}\Url}\fi

\bibitem[Albergo and Vanden-Eijnden(2023)]{albergo2023building}
Michael~S. Albergo and Eric Vanden-Eijnden.
\newblock Building normalizing flows with stochastic interpolants.
\newblock In \emph{International Conference on Learning Representations}, 2023.

\bibitem[Albergo et~al.(2023)Albergo, Boffi, and
  Vanden-Eijnden]{albergoboffivandeneijnden2023}
Michael~S. Albergo, Nicholas~M. Boffi, and Eric Vanden-Eijnden.
\newblock Stochastic interpolants: A unifying framework for flows and
  diffusions.
\newblock \emph{arXiv preprint arXiv:2303.08797}, 2023.

\bibitem[Altschuler et~al.(2021)Altschuler, Chewi, Gerber, and
  Stromme]{altschuler2021averaging}
Jason Altschuler, Sinho Chewi, Patrik~R Gerber, and Austin Stromme.
\newblock Averaging on the bures-wasserstein manifold: dimension-free
  convergence of gradient descent.
\newblock \emph{Advances in Neural Information Processing Systems},
  34:\penalty0 22132--22145, 2021.

\bibitem[Ambrosio et~al.(2008)Ambrosio, Gigli, and
  Savar{\'e}]{ambrosio2008gradient}
Luigi Ambrosio, Nicola Gigli, and Giuseppe Savar{\'e}.
\newblock \emph{Gradient Flows in Metric Spaces and in the Space of Probability
  Measures}.
\newblock Lectures in Mathematics ETH Z{\"u}rich. Birkh{\"a}user, Basel, second
  edition, 2008.

\bibitem[Arbel et~al.(2019)Arbel, Korba, Salim, and Gretton]{arbel2019maximum}
Michael Arbel, Anna Korba, Adil Salim, and Arthur Gretton.
\newblock Maximum mean discrepancy gradient flow.
\newblock In \emph{Advances in Neural Information Processing Systems 32}, 2019.

\bibitem[Bach(2022)]{bach2022information}
Francis Bach.
\newblock Information theory with kernel methods.
\newblock \emph{IEEE Transactions on Information Theory}, 69\penalty0
  (2):\penalty0 752--775, 2022.

\bibitem[Berlinet and Thomas-Agnan(2004)]{berlinet2004reproducing}
Alain Berlinet and Christine Thomas-Agnan.
\newblock \emph{Reproducing Kernel {H}ilbert Spaces in Probability and
  Statistics}.
\newblock Kluwer Academic Publishers, Boston, 2004.

\bibitem[Bertrand et~al.(2025)Bertrand, Gagneux, Massias, and
  Emonet]{bertrand2025closed}
Quentin Bertrand, Anne Gagneux, Mathurin Massias, and R{\'e}mi Emonet.
\newblock On the closed-form of flow matching: Generalization does not arise
  from target stochasticity.
\newblock In \emph{Advances in Neural Information Processing Systems 38}, 2025.

\bibitem[Bhatia et~al.(2019)Bhatia, Jain, and Lim]{bhatia2019bures}
Rajendra Bhatia, Tanvi Jain, and Yongdo Lim.
\newblock On the {B}ures--{W}asserstein distance between positive definite
  matrices.
\newblock \emph{Expositiones Mathematicae}, 37\penalty0 (2):\penalty0 165--191,
  2019.

\bibitem[Bonnaire et~al.(2025)Bonnaire, Urfin, Biroli, and
  M{\'e}zard]{bonnaire2025why}
Tony Bonnaire, Rapha{\"e}l Urfin, Giulio Biroli, and Marc M{\'e}zard.
\newblock Why diffusion models don't memorize: The role of implicit dynamical
  regularization in training.
\newblock In \emph{Advances in Neural Information Processing Systems 38}, 2025.

\bibitem[Bonneel et~al.(2015)Bonneel, Rabin, Peyr{\'e}, and
  Pfister]{bonneel2015sliced}
Nicolas Bonneel, Julien Rabin, Gabriel Peyr{\'e}, and Hanspeter Pfister.
\newblock Sliced and {R}adon {W}asserstein barycenters of measures.
\newblock \emph{Journal of Mathematical Imaging and Vision}, 51\penalty0
  (1):\penalty0 22--45, 2015.

\bibitem[Brown et~al.(2020)Brown, Mann, Ryder, et~al.]{brown2020language}
Tom~B. Brown, Benjamin Mann, Nick Ryder, et~al.
\newblock Language models are few-shot learners.
\newblock In \emph{Advances in Neural Information Processing Systems 33}, 2020.

\bibitem[Carlini et~al.(2023)Carlini, Hayes, Nasr, Jagielski, Sehwag,
  Tram{\`e}r, Balle, Ippolito, and Wallace]{carlini2023extracting}
Nicholas Carlini, Jamie Hayes, Milad Nasr, Matthew Jagielski, Vikash Sehwag,
  Florian Tram{\`e}r, Borja Balle, Daphne Ippolito, and Eric Wallace.
\newblock Extracting training data from diffusion models.
\newblock In \emph{32nd USENIX Security Symposium}, 2023.

\bibitem[Chen et~al.(2010)Chen, Welling, and Smola]{chen2010super}
Yutian Chen, Max Welling, and Alex Smola.
\newblock Super-samples from kernel herding.
\newblock In \emph{Proceedings of the 26th Conference on Uncertainty in
  Artificial Intelligence}, pages 109--116, 2010.

\bibitem[Chewi et~al.(2020)Chewi, Maunu, Rigollet, and
  Stromme]{chewi2020gradient}
Sinho Chewi, Tyler Maunu, Philippe Rigollet, and Austin~J. Stromme.
\newblock Gradient descent algorithms for {B}ures--{W}asserstein barycenters.
\newblock In \emph{Proceedings of Thirty Third Conference on Learning Theory},
  volume 125 of \emph{Proceedings of Machine Learning Research}, pages
  1276--1304, 2020.

\bibitem[Cuesta-Albertos et~al.(1996)Cuesta-Albertos, Matr{\'a}n-Bea, and
  Tuero-D{\'i}az]{cuesta1996lower}
Juan~Antonio Cuesta-Albertos, Carlos Matr{\'a}n-Bea, and Araceli
  Tuero-D{\'i}az.
\newblock On lower bounds for the {$L^2$}-{W}asserstein metric in a {H}ilbert
  space.
\newblock \emph{Journal of Theoretical Probability}, 9\penalty0 (2):\penalty0
  263--283, 1996.

\bibitem[Douglas(1966)]{douglas1966majorization}
Ronald~G. Douglas.
\newblock On majorization, factorization, and range inclusion of operators on
  {H}ilbert space.
\newblock \emph{Proceedings of the American Mathematical Society}, 17\penalty0
  (2):\penalty0 413--415, 1966.

\bibitem[Dowson and Landau(1982)]{dowson1982frechet}
D.~C. Dowson and B.~V. Landau.
\newblock The {F}r{\'e}chet distance between multivariate normal distributions.
\newblock \emph{Journal of Multivariate Analysis}, 12\penalty0 (3):\penalty0
  450--455, 1982.

\bibitem[Dziugaite et~al.(2015)Dziugaite, Roy, and
  Ghahramani]{dziugaite2015training}
Gintare~Karolina Dziugaite, Daniel~M. Roy, and Zoubin Ghahramani.
\newblock Training generative neural networks via maximum mean discrepancy
  optimization.
\newblock In \emph{Proceedings of the Thirty-First Conference on Uncertainty in
  Artificial Intelligence}, pages 258--267, 2015.

\bibitem[Feydy et~al.(2019)Feydy, S{\'e}journ{\'e}, Vialard, Amari, Trouv{\'e},
  and Peyr{\'e}]{feydy2019interpolating}
Jean Feydy, Thibault S{\'e}journ{\'e}, Fran{\c{c}}ois-Xavier Vialard, Shun-ichi
  Amari, Alain Trouv{\'e}, and Gabriel Peyr{\'e}.
\newblock Interpolating between optimal transport and {MMD} using {S}inkhorn
  divergences.
\newblock In \emph{Proceedings of the 22nd International Conference on
  Artificial Intelligence and Statistics}, volume~89 of \emph{Proceedings of
  Machine Learning Research}, pages 2681--2690, 2019.

\bibitem[Fukumizu et~al.(2004)Fukumizu, Bach, and
  Jordan]{fukumizu2004dimensionality}
Kenji Fukumizu, Francis~R. Bach, and Michael~I. Jordan.
\newblock Dimensionality reduction for supervised learning with reproducing
  kernel {H}ilbert spaces.
\newblock \emph{Journal of Machine Learning Research}, 5:\penalty0 73--99,
  2004.

\bibitem[Galashov et~al.(2025)Galashov, De~Bortoli, and
  Gretton]{galashov2025deep}
Alexandre Galashov, Valentin De~Bortoli, and Arthur Gretton.
\newblock Deep {MMD} gradient flow without adversarial training.
\newblock In \emph{International Conference on Learning Representations}, 2025.

\bibitem[Gelbrich(1990)]{gelbrich1990formula}
Matthias Gelbrich.
\newblock On a formula for the {$L^2$} {W}asserstein metric between measures on
  {E}uclidean and {H}ilbert spaces.
\newblock \emph{Mathematische Nachrichten}, 147\penalty0 (1):\penalty0
  185--203, 1990.

\bibitem[Ghosh et~al.(2020)Ghosh, Sajjadi, Vergari, Black, and
  Sch{\"o}lkopf]{ghosh2020variational}
Partha Ghosh, Mehdi S.~M. Sajjadi, Antonio Vergari, Michael Black, and Bernhard
  Sch{\"o}lkopf.
\newblock From variational to deterministic autoencoders.
\newblock In \emph{International Conference on Learning Representations}, 2020.

\bibitem[Glaser et~al.(2021)Glaser, Arbel, and Gretton]{glaser2021kale}
Pierre Glaser, Michael Arbel, and Arthur Gretton.
\newblock {KALE} flow: A relaxed {KL} gradient flow for probabilities with
  disjoint support.
\newblock In \emph{Advances in Neural Information Processing Systems 34}, 2021.

\bibitem[Goodfellow et~al.(2014)Goodfellow, Pouget-Abadie, Mirza, Xu,
  Warde-Farley, Ozair, Courville, and Bengio]{goodfellow2014generative}
Ian Goodfellow, Jean Pouget-Abadie, Mehdi Mirza, Bing Xu, David Warde-Farley,
  Sherjil Ozair, Aaron Courville, and Yoshua Bengio.
\newblock Generative adversarial nets.
\newblock In \emph{Advances in Neural Information Processing Systems 27}, pages
  2672--2680, 2014.

\bibitem[Gretton et~al.(2012)Gretton, Borgwardt, Rasch, Sch{\"o}lkopf, and
  Smola]{gretton2012kernel}
Arthur Gretton, Karsten~M. Borgwardt, Malte~J. Rasch, Bernhard Sch{\"o}lkopf,
  and Alexander Smola.
\newblock A kernel two-sample test.
\newblock \emph{Journal of Machine Learning Research}, 13:\penalty0 723--773,
  2012.

\bibitem[Gu et~al.(2025)Gu, Du, Pang, Li, Lin, and Wang]{gu2025memorization}
Xiangming Gu, Chao Du, Tianyu Pang, Chongxuan Li, Min Lin, and Ye~Wang.
\newblock On memorization in diffusion models.
\newblock \emph{Transactions on Machine Learning Research}, 2025.

\bibitem[Hertrich et~al.(2024)Hertrich, Wald, Altekr{\"u}ger, and
  Hagemann]{hertrich2024generative}
Johannes Hertrich, Christian Wald, Fabian Altekr{\"u}ger, and Paul Hagemann.
\newblock Generative sliced {MMD} flows with {R}iesz kernels.
\newblock In \emph{International Conference on Learning Representations}, 2024.

\bibitem[Heusel et~al.(2017)Heusel, Ramsauer, Unterthiner, Nessler, and
  Hochreiter]{heusel2017gans}
Martin Heusel, Hubert Ramsauer, Thomas Unterthiner, Bernhard Nessler, and Sepp
  Hochreiter.
\newblock {GAN}s trained by a two time-scale update rule converge to a local
  {N}ash equilibrium.
\newblock In \emph{Advances in Neural Information Processing Systems 30}, 2017.

\bibitem[Ho et~al.(2020)Ho, Jain, and Abbeel]{ho2020denoising}
Jonathan Ho, Ajay Jain, and Pieter Abbeel.
\newblock Denoising diffusion probabilistic models.
\newblock In \emph{Advances in Neural Information Processing Systems 33}, pages
  6840--6851, 2020.

\bibitem[Jaffe and Santoro(2026)]{jaffe2026large}
Adam~Q. Jaffe and Leonardo~V. Santoro.
\newblock Large deviations for {B}ures--{W}asserstein barycenters.
\newblock \emph{The Annals of Applied Probability}, 2026.
\newblock To appear. arXiv:2409.11384.

\bibitem[Janati et~al.(2020)Janati, Muzellec, Peyr{\'e}, and
  Cuturi]{janati2020entropic}
Hicham Janati, Boris Muzellec, Gabriel Peyr{\'e}, and Marco Cuturi.
\newblock Entropic optimal transport between unbalanced {G}aussian measures has
  a closed form.
\newblock In \emph{Advances in Neural Information Processing Systems 33}, 2020.

\bibitem[Kadkhodaie et~al.(2024)Kadkhodaie, Guth, Simoncelli, and
  Mallat]{kadkhodaie2024generalization}
Zahra Kadkhodaie, Florentin Guth, Eero~P. Simoncelli, and St{\'e}phane Mallat.
\newblock Generalization in diffusion models arises from geometry-adaptive
  harmonic representations.
\newblock In \emph{International Conference on Learning Representations}, 2024.

\bibitem[Kamb and Ganguli(2025)]{kamb2025analytic}
Mason Kamb and Surya Ganguli.
\newblock An analytic theory of creativity in convolutional diffusion models.
\newblock In \emph{Proceedings of the 42nd International Conference on Machine
  Learning}, volume 267 of \emph{Proceedings of Machine Learning Research},
  2025.

\bibitem[Karras et~al.(2022)Karras, Aittala, Aila, and
  Laine]{karras2022elucidating}
Tero Karras, Miika Aittala, Timo Aila, and Samuli Laine.
\newblock Elucidating the design space of diffusion-based generative models.
\newblock In \emph{Advances in Neural Information Processing Systems 35}, 2022.

\bibitem[Kingma and Welling(2014)]{kingma2014auto}
Diederik~P. Kingma and Max Welling.
\newblock Auto-encoding variational {B}ayes.
\newblock In \emph{International Conference on Learning Representations}, 2014.

\bibitem[Kynk{\"a}{\"a}nniemi et~al.(2019)Kynk{\"a}{\"a}nniemi, Karras, Laine,
  Lehtinen, and Aila]{kynkaanniemi2019improved}
Tuomas Kynk{\"a}{\"a}nniemi, Tero Karras, Samuli Laine, Jaakko Lehtinen, and
  Timo Aila.
\newblock Improved precision and recall metric for assessing generative models.
\newblock In \emph{Advances in Neural Information Processing Systems 32}, 2019.

\bibitem[Lambert et~al.(2022)Lambert, Chewi, Bach, Bonnabel, and
  Rigollet]{lambert2022variational}
Marc Lambert, Sinho Chewi, Francis Bach, Silv{\`e}re Bonnabel, and Philippe
  Rigollet.
\newblock Variational inference via {W}asserstein gradient flows.
\newblock In \emph{Advances in Neural Information Processing Systems 35}, 2022.

\bibitem[LeCun et~al.(1998)LeCun, Bottou, Bengio, and
  Haffner]{lecun1998gradient}
Yann LeCun, L{\'e}on Bottou, Yoshua Bengio, and Patrick Haffner.
\newblock Gradient-based learning applied to document recognition.
\newblock \emph{Proceedings of the IEEE}, 86\penalty0 (11):\penalty0
  2278--2324, 1998.

\bibitem[Li et~al.(2024)Li, Dai, and Qu]{li2024understanding}
Xiang Li, Yixiang Dai, and Qing Qu.
\newblock Understanding generalizability of diffusion models requires
  rethinking the hidden {G}aussian structure.
\newblock In \emph{Advances in Neural Information Processing Systems 37}, 2024.

\bibitem[Li et~al.(2015)Li, Swersky, and Zemel]{li2015generative}
Yujia Li, Kevin Swersky, and Rich Zemel.
\newblock Generative moment matching networks.
\newblock In \emph{Proceedings of the 32nd International Conference on Machine
  Learning}, volume~37 of \emph{Proceedings of Machine Learning Research},
  pages 1718--1727, 2015.

\bibitem[Lipman et~al.(2023)Lipman, Chen, Ben-Hamu, Nickel, and
  Le]{lipman2023flow}
Yaron Lipman, Ricky T.~Q. Chen, Heli Ben-Hamu, Maximilian Nickel, and Matthew
  Le.
\newblock Flow matching for generative modeling.
\newblock In \emph{International Conference on Learning Representations}, 2023.

\bibitem[Liu et~al.(2023)Liu, Gong, and Liu]{liu2023flow}
Xingchao Liu, Chengyue Gong, and Qiang Liu.
\newblock Flow straight and fast: Learning to generate and transfer data with
  rectified flow.
\newblock In \emph{International Conference on Learning Representations}, 2023.

\bibitem[Liutkus et~al.(2019)Liutkus, {\c{S}}im{\c{s}}ekli, Majewski, Durmus,
  and St{\"o}ter]{liutkus2019sliced}
Antoine Liutkus, Umut {\c{S}}im{\c{s}}ekli, Szymon Majewski, Alain Durmus, and
  Fabian-Robert St{\"o}ter.
\newblock Sliced-{W}asserstein flows: Nonparametric generative modeling via
  optimal transport and diffusions.
\newblock In \emph{Proceedings of the 36th International Conference on Machine
  Learning}, volume~97 of \emph{Proceedings of Machine Learning Research},
  pages 4104--4113, 2019.

\bibitem[Mallasto et~al.(2022)Mallasto, Gerolin, and Minh]{mallasto2022entropy}
Anton Mallasto, Augusto Gerolin, and H{\`a}~Quang Minh.
\newblock Entropy-regularized 2-{W}asserstein distance between {G}aussian
  measures.
\newblock \emph{Information Geometry}, 5:\penalty0 289--323, 2022.

\bibitem[Masarotto et~al.(2019)Masarotto, Panaretos, and
  Zemel]{masarotto2019procrustes}
Valentina Masarotto, Victor~M. Panaretos, and Yoav Zemel.
\newblock {P}rocrustes metrics on covariance operators and optimal
  transportation of {G}aussian processes.
\newblock \emph{Sankhya A}, 81\penalty0 (1):\penalty0 172--213, 2019.

\bibitem[Minh(2023)]{minh2023entropic}
H{\`a}~Quang Minh.
\newblock Entropic regularization of {W}asserstein distance between
  infinite-dimensional {G}aussian measures and {G}aussian processes.
\newblock \emph{Journal of Theoretical Probability}, 36\penalty0 (1):\penalty0
  201--296, 2023.

\bibitem[Muandet et~al.(2017)Muandet, Fukumizu, Sriperumbudur, and
  Sch{\"o}lkopf]{muandet2017kernel}
Krikamol Muandet, Kenji Fukumizu, Bharath Sriperumbudur, and Bernhard
  Sch{\"o}lkopf.
\newblock Kernel mean embedding of distributions: A review and beyond.
\newblock \emph{Foundations and Trends in Machine Learning}, 10\penalty0
  (1--2):\penalty0 1--141, 2017.

\bibitem[Oko et~al.(2023)Oko, Akiyama, and Suzuki]{oko2023diffusion}
Kazusato Oko, Shunta Akiyama, and Taiji Suzuki.
\newblock Diffusion models are minimax optimal distribution estimators.
\newblock In \emph{Proceedings of the 40th International Conference on Machine
  Learning}, volume 202 of \emph{Proceedings of Machine Learning Research},
  pages 26517--26582, 2023.

\bibitem[Papamakarios et~al.(2021)Papamakarios, Nalisnick, Rezende, Mohamed,
  and Lakshminarayanan]{papamakarios2021normalizing}
George Papamakarios, Eric Nalisnick, Danilo~Jimenez Rezende, Shakir Mohamed,
  and Balaji Lakshminarayanan.
\newblock Normalizing flows for probabilistic modeling and inference.
\newblock \emph{Journal of Machine Learning Research}, 22\penalty0
  (57):\penalty0 1--64, 2021.

\bibitem[Rabin et~al.(2011)Rabin, Peyr{\'e}, Delon, and
  Bernot]{rabin2011wasserstein}
Julien Rabin, Gabriel Peyr{\'e}, Julie Delon, and Marc Bernot.
\newblock Wasserstein barycenter and its application to texture mixing.
\newblock In \emph{Scale Space and Variational Methods in Computer Vision (SSVM
  2011)}, volume 6667 of \emph{Lecture Notes in Computer Science}, pages
  435--446. Springer, 2011.

\bibitem[Rahimi and Recht(2007)]{rahimi2007random}
Ali Rahimi and Benjamin Recht.
\newblock Random features for large-scale kernel machines.
\newblock In \emph{Advances in Neural Information Processing Systems 20}, 2007.

\bibitem[Robbins and Monro(1951)]{robbins1951stochastic}
Herbert Robbins and Sutton Monro.
\newblock A stochastic approximation method.
\newblock \emph{The Annals of Mathematical Statistics}, 22\penalty0
  (3):\penalty0 400--407, 1951.

\bibitem[Rombach et~al.(2022)Rombach, Blattmann, Lorenz, Esser, and
  Ommer]{rombach2022high}
Robin Rombach, Andreas Blattmann, Dominik Lorenz, Patrick Esser, and Bj{\"o}rn
  Ommer.
\newblock High-resolution image synthesis with latent diffusion models.
\newblock In \emph{Proceedings of the IEEE/CVF Conference on Computer Vision
  and Pattern Recognition}, pages 10684--10695, 2022.

\bibitem[Ronneberger et~al.(2015)Ronneberger, Fischer, and
  Brox]{ronneberger2015unet}
Olaf Ronneberger, Philipp Fischer, and Thomas Brox.
\newblock {U-Net}: Convolutional networks for biomedical image segmentation.
\newblock In \emph{Medical Image Computing and Computer-Assisted Intervention
  (MICCAI 2015)}, volume 9351 of \emph{Lecture Notes in Computer Science},
  pages 234--241. Springer, 2015.

\bibitem[Rudi et~al.(2015)Rudi, Camoriano, and Rosasco]{rudi2015less}
Alessandro Rudi, Raffaello Camoriano, and Lorenzo Rosasco.
\newblock Less is more: {N}ystr{\"o}m computational regularization.
\newblock In \emph{Advances in Neural Information Processing Systems 28}, pages
  1657--1665, 2015.

\bibitem[Santoro(2026)]{santoro2026explicit}
Leonardo~V. Santoro.
\newblock Explicit regularisation in lifted {G}aussian transport: Memorisation
  and generalisation.
\newblock In preparation, 2026.

\bibitem[Santoro and Panaretos(2025{\natexlab{a}})]{santoro2025large}
Leonardo~V. Santoro and Victor~M. Panaretos.
\newblock Large sample theory for {B}ures--{W}asserstein barycentres.
\newblock \emph{The Annals of Applied Probability}, 35\penalty0 (5):\penalty0
  3215--3241, 2025{\natexlab{a}}.
\newblock \doi{10.1214/25-AAP2192}.

\bibitem[Santoro and Panaretos(2025{\natexlab{b}})]{santoro2025likelihood}
Leonardo~V. Santoro and Victor~M. Panaretos.
\newblock Likelihood ratio tests by kernel {G}aussian embedding.
\newblock arXiv:2508.07982, 2025{\natexlab{b}}.

\bibitem[Santoro and Panaretos(2026)]{santoro2026statistical}
Leonardo~V. Santoro and Victor~M. Panaretos.
\newblock Statistical inference for {B}ures--{W}asserstein flows.
\newblock \emph{Bernoulli}, 32\penalty0 (4):\penalty0 2686--2710, 2026.
\newblock \doi{10.3150/25-BEJ1942}.

\bibitem[Santoro et~al.(2026)Santoro, Waghmare, and
  Panaretos]{santoro2026separation}
Leonardo~V. Santoro, Kartik~G. Waghmare, and Victor~M. Panaretos.
\newblock Kernel embeddings and the separation of measure phenomenon.
\newblock \emph{Proceedings of the National Academy of Sciences of the USA},
  123, 2026.
\newblock \doi{10.1073/pnas.2522504123}.

\bibitem[Scarvelis et~al.(2025)Scarvelis, Borde, and
  Solomon]{scarvelis2025closed}
Christopher Scarvelis, Haitz S{\'a}ez de~Oc{\'a}riz Borde, and Justin Solomon.
\newblock Closed-form diffusion models.
\newblock \emph{Transactions on Machine Learning Research}, 2025.

\bibitem[Smola et~al.(2007)Smola, Gretton, Song, and
  Sch{\"o}lkopf]{smola2007hilbert}
Alex Smola, Arthur Gretton, Le~Song, and Bernhard Sch{\"o}lkopf.
\newblock A {H}ilbert space embedding for distributions.
\newblock In \emph{Algorithmic Learning Theory (ALT 2007)}, volume 4754 of
  \emph{Lecture Notes in Computer Science}, pages 13--31. Springer, 2007.

\bibitem[Sohl-Dickstein et~al.(2015)Sohl-Dickstein, Weiss, Maheswaranathan, and
  Ganguli]{sohl2015deep}
Jascha Sohl-Dickstein, Eric Weiss, Niru Maheswaranathan, and Surya Ganguli.
\newblock Deep unsupervised learning using nonequilibrium thermodynamics.
\newblock In \emph{Proceedings of the 32nd International Conference on Machine
  Learning}, volume~37 of \emph{Proceedings of Machine Learning Research},
  pages 2256--2265, 2015.

\bibitem[Somepalli et~al.(2023)Somepalli, Singla, Goldblum, Geiping, and
  Goldstein]{somepalli2023diffusion}
Gowthami Somepalli, Vasu Singla, Micah Goldblum, Jonas Geiping, and Tom
  Goldstein.
\newblock Diffusion art or digital forgery? {I}nvestigating data replication in
  diffusion models.
\newblock In \emph{Proceedings of the IEEE/CVF Conference on Computer Vision
  and Pattern Recognition}, pages 6048--6058, 2023.

\bibitem[Song et~al.(2021{\natexlab{a}})Song, Meng, and
  Ermon]{song2021denoising}
Jiaming Song, Chenlin Meng, and Stefano Ermon.
\newblock Denoising diffusion implicit models.
\newblock In \emph{International Conference on Learning Representations},
  2021{\natexlab{a}}.

\bibitem[Song et~al.(2021{\natexlab{b}})Song, Sohl-Dickstein, Kingma, Kumar,
  Ermon, and Poole]{song2021score}
Yang Song, Jascha Sohl-Dickstein, Diederik~P. Kingma, Abhishek Kumar, Stefano
  Ermon, and Ben Poole.
\newblock Score-based generative modeling through stochastic differential
  equations.
\newblock In \emph{International Conference on Learning Representations},
  2021{\natexlab{b}}.

\bibitem[Song et~al.(2023)Song, Dhariwal, Chen, and
  Sutskever]{song2023consistency}
Yang Song, Prafulla Dhariwal, Mark Chen, and Ilya Sutskever.
\newblock Consistency models.
\newblock In \emph{Proceedings of the 40th International Conference on Machine
  Learning}, volume 202 of \emph{Proceedings of Machine Learning Research},
  pages 32211--32252, 2023.

\bibitem[Sriperumbudur et~al.(2010)Sriperumbudur, Gretton, Fukumizu,
  Sch{\"o}lkopf, and Lanckriet]{sriperumbudur2010hilbert}
Bharath~K. Sriperumbudur, Arthur Gretton, Kenji Fukumizu, Bernhard
  Sch{\"o}lkopf, and Gert R.~G. Lanckriet.
\newblock {H}ilbert space embeddings and metrics on probability measures.
\newblock \emph{Journal of Machine Learning Research}, 11:\penalty0 1517--1561,
  2010.

\bibitem[Sriperumbudur et~al.(2011)Sriperumbudur, Fukumizu, and
  Lanckriet]{sriperumbudur2011universality}
Bharath~K. Sriperumbudur, Kenji Fukumizu, and Gert R.~G. Lanckriet.
\newblock Universality, characteristic kernels and {RKHS} embedding of
  measures.
\newblock \emph{Journal of Machine Learning Research}, 12:\penalty0 2389--2410,
  2011.

\bibitem[Stein et~al.(2023)Stein, Cresswell, Hosseinzadeh, Sui, Ross,
  Villecroze, Liu, Caterini, Taylor, and Loaiza-Ganem]{stein2023exposing}
George Stein, Jesse~C. Cresswell, Rasa Hosseinzadeh, Yi~Sui, Brendan~Leigh
  Ross, Valentin Villecroze, Zhaoyan Liu, Anthony~L. Caterini, J.~Eric~T.
  Taylor, and Gabriel Loaiza-Ganem.
\newblock Exposing flaws of generative model evaluation metrics and their
  unfair treatment of diffusion models.
\newblock In \emph{Advances in Neural Information Processing Systems 36}, 2023.

\bibitem[Steinwart and Christmann(2008)]{steinwart2008support}
Ingo Steinwart and Andreas Christmann.
\newblock \emph{Support Vector Machines}.
\newblock Springer, New York, 2008.

\bibitem[Sz{\'e}kely and Rizzo(2013)]{szekely2013energy}
G{\'a}bor~J. Sz{\'e}kely and Maria~L. Rizzo.
\newblock Energy statistics: A class of statistics based on distances.
\newblock \emph{Journal of Statistical Planning and Inference}, 143\penalty0
  (8):\penalty0 1249--1272, 2013.

\bibitem[Tong et~al.(2024)Tong, Fatras, Malkin, Huguet, Zhang, Rector-Brooks,
  Wolf, and Bengio]{tong2024improving}
Alexander Tong, Kilian Fatras, Nikolay Malkin, Guillaume Huguet, Yanlei Zhang,
  Jarrid Rector-Brooks, Guy Wolf, and Yoshua Bengio.
\newblock Improving and generalizing flow-based generative models with
  minibatch optimal transport.
\newblock \emph{Transactions on Machine Learning Research}, 2024.

\bibitem[Vaswani et~al.(2017)Vaswani, Shazeer, Parmar, Uszkoreit, Jones, Gomez,
  Kaiser, and Polosukhin]{vaswani2017attention}
Ashish Vaswani, Noam Shazeer, Niki Parmar, Jakob Uszkoreit, Llion Jones,
  Aidan~N. Gomez, {\L}ukasz Kaiser, and Illia Polosukhin.
\newblock Attention is all you need.
\newblock In \emph{Advances in Neural Information Processing Systems 30}, 2017.

\bibitem[Wang and Vastola(2024)]{wang2024unreasonable}
Binxu Wang and John~J. Vastola.
\newblock The unreasonable effectiveness of {G}aussian score approximation for
  diffusion models and its applications.
\newblock \emph{Transactions on Machine Learning Research}, 2024.

\bibitem[Williams and Seeger(2001)]{williams2001using}
Christopher K.~I. Williams and Matthias Seeger.
\newblock Using the {N}ystr{\"o}m method to speed up kernel machines.
\newblock In \emph{Advances in Neural Information Processing Systems 13}, pages
  682--688. MIT Press, 2001.

\bibitem[Yadav and Bottou(2019)]{yadav2019cold}
Chhavi Yadav and L{\'e}on Bottou.
\newblock Cold case: The lost {MNIST} digits.
\newblock In \emph{Advances in Neural Information Processing Systems 32}, 2019.

\bibitem[Yoon et~al.(2023)Yoon, Choi, Kwon, and Ryu]{yoon2023diffusion}
TaeHo Yoon, Joo~Young Choi, Sehyun Kwon, and Ernest~K. Ryu.
\newblock Diffusion probabilistic models generalize when they fail to memorize.
\newblock In \emph{ICML 2023 Workshop on Structured Probabilistic Inference and
  Generative Modeling}, 2023.

\bibitem[Yun and Zemel(2025)]{yun2025gaussian}
Ho~Yun and Yoav Zemel.
\newblock Gaussian optimal transport beyond brenier's theorem.
\newblock \emph{arXiv preprint arXiv:2512.21464}, 2025.

\bibitem[Zhang et~al.(2020)Zhang, Wang, and Nehorai]{zhang2020optimal}
Zhen Zhang, Mianzhi Wang, and Arye Nehorai.
\newblock Optimal transport in reproducing kernel {H}ilbert spaces: Theory and
  applications.
\newblock \emph{IEEE Transactions on Pattern Analysis and Machine
  Intelligence}, 42\penalty0 (7):\penalty0 1741--1754, 2020.

\bibitem[Zhou(2008)]{zhou2008derivative}
Ding-Xuan Zhou.
\newblock Derivative reproducing properties for kernel methods in learning
  theory.
\newblock \emph{Journal of Computational and Applied Mathematics}, 220\penalty0
  (1--2):\penalty0 456--463, 2008.
\newblock \doi{10.1016/j.cam.2007.08.023}.

\end{thebibliography}

\end{document}